\documentclass[11pt]{article}
\usepackage[formal,fulllinks]{zihan}
\usepackage{array}

\newcommand{\ours}{\textsc{Preplay}}        
\newcommand{\dbar}{\bar{\delta}}
\newcommand{\qnn}{\texttt{err\_q99}}
\newcommand{\lewm}{\texttt{Le\discretionary{-}{}{}World\discretionary{-}{}{}Model}}
\newcommand{\intact}{\texttt{INTACT}}

\title{Don't Shoot from One End:\\A Preplay Planner for Frozen JEPA World Models}
\shorttitle{Don't Shoot from One End: A Preplay Planner for Frozen JEPA World Models}
\authors{Zihan Jin, Shawn Li, Yuehan Qin, Defu Cao, Yue Zhao}
\affiliations{University of Southern California}
\date{December 2026}
\codeurl{\url{https://github.com/Zihan-Zoe/PreplayWM}}
\dataurl{\url{https://huggingface.co/datasets/Zihan-Zoe/PreplayWM-OOD}}
\email{\href{mailto:zihanjin@usc.edu}{\texttt{zihanjin@usc.edu}}}

\begin{document}
\maketitle

\begin{abstract}
Pretrained JEPA world models predict latent dynamics accurately, yet planning with them fails on long-horizon tasks that require a detour. The cause lies in how planning is posed: existing planners fix only the current state and push the predicted future toward the goal, but latent distance does not measure reachability, so paths that must first move away from the goal lose to staying stuck at the obstacle. Fixing both the current state and the goal removes this bias but raises a harder question: in a frozen, unlabeled latent space, which transitions can actually be executed? We introduce \ours{}, a planner built around a world-model-consistent feasibility test: a lightweight inverse dynamics model proposes the action for a latent step, and the frozen world model verifies whether it reaches its target. This one test lets \ours{} stitch training trajectories into a graph of executable transitions, plan without backpropagating through the world model, and detect and replan around obstacles that are invisible in the image, using a single planner configuration shared across all environments and world models. Across four benchmarks and two families of world models, \ours{} raises long-detour success from 8.0\% to 85.0\% with about 1,400$\times$ fewer world-model calls than sampling-based planning, outperforms a planner trained jointly with its world model, and lifts success under invisible obstacles from near zero to up to 66\%.
\end{abstract}

\section{Introduction}
\label{sec:intro}

JEPA world models such as \lewm{}~\citep{maes2026lewm} learn to predict future latent states directly from pixels, without reconstructing images, and their predictions are accurate on standard control benchmarks. To use such a model for control, one needs a planner that finds a sequence of actions leading from the current image to a goal image.

Almost all current JEPA planners work the same way. They start from the current latent state, guess an action sequence, roll the world model forward, and adjust the actions so that the final predicted state is close to the goal. The adjustment is done by sampling (the cross-entropy method, CEM) or by gradient descent~\citep{pham2026leap}. We call this \emph{single-end shooting}, because only the start of the trajectory is fixed. \intact{}~\citep{sun2026intact} takes a different route: it retrains the world model together with a learned actor that picks each action greedily from the remaining distance to the goal.

\begin{figure}[t]
\centering
\includegraphics[width=\textwidth]{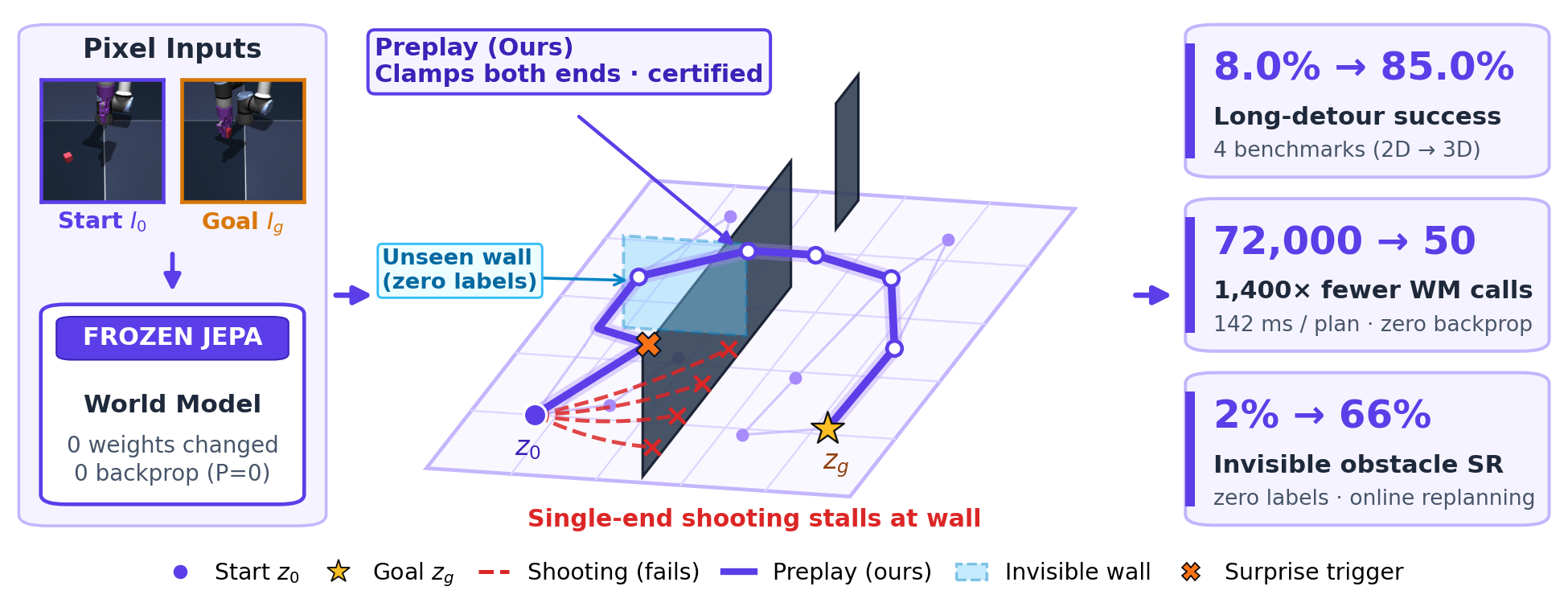}
\caption{\textbf{\ours{} at a glance.} Left: pixel observations $(I_0, I_g)$ are encoded by a frozen JEPA world model with zero weight updates and zero backpropagation through the model ($P{=}0$). Center: single-end shooting (red) stalls in front of a barrier, whereas \ours{} (purple) clamps both $(z_0, z_g)$ on a model-certified latent graph to detour through the doorway and replan around an unseen obstacle (cyan) when a surprise trigger ($\times$) fires. Right: headline gains across four benchmarks from 2D navigation to 3D manipulation (Table~\ref{tab:main}, Figure~\ref{fig:teaser}, Table~\ref{tab:ood}).}
\label{fig:hero}
\end{figure}

Both approaches work when the goal is roughly in a straight line from the start. They fail when it is not. Consider a navigation task where the goal is in the next room and a wall is in the way. Any action sequence that moves toward the doorway first moves \emph{away} from the goal, so its final state looks worse than staying near the wall. Single-end shooting therefore settles next to the wall. In our experiments this happens on all four benchmarks: on hard long-horizon tasks, \lewm{} with CEM succeeds only 8.0\% of the time on average, and giving it a longer planning horizon does not help (Section~\ref{subsec:main}). Figure~\ref{fig:hero} previews the effect of replacing the planner.

\begin{figure}[t]
\centering
\resizebox{\textwidth}{!}{\input{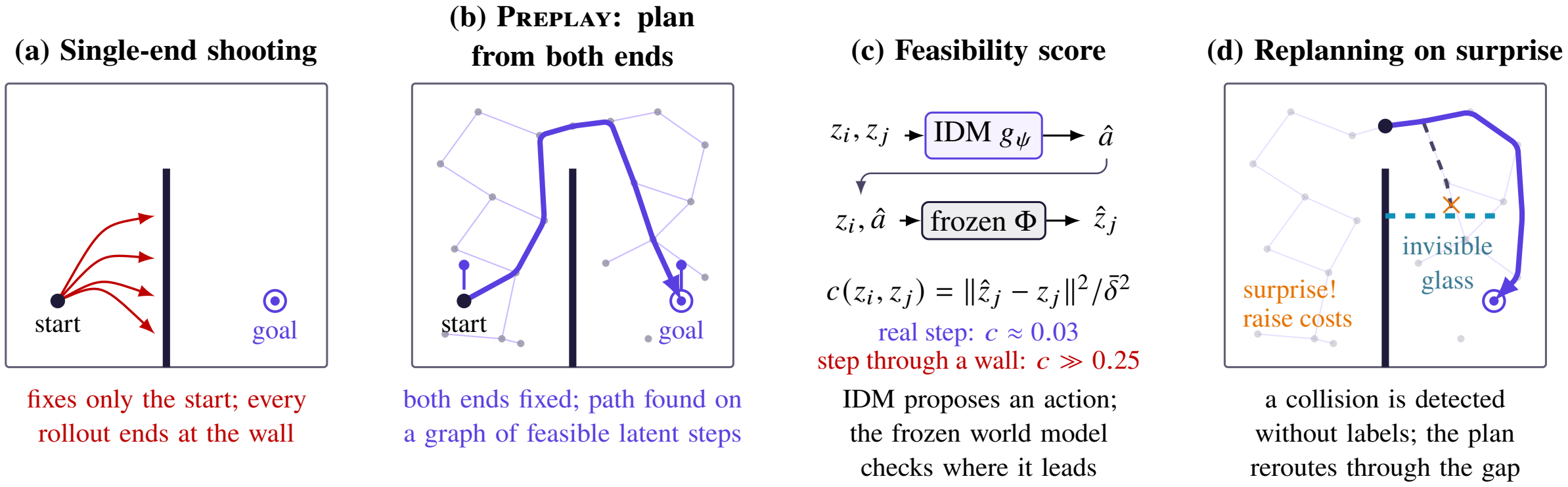}}
\caption{\textbf{How \ours{} works} (illustrated on a two-room navigation task). (a)~Single-end shooting fixes only the start and optimizes the rollout's end point; on a detour task every rollout ends at the wall. (b)~\ours{} fixes both the start and the goal and finds a path between them on a graph of latent steps that are known to be executable. (c)~Whether a step is executable is decided by the feasibility score: an inverse dynamics model proposes an action, the frozen world model predicts where it leads, and the miss is measured in units of the typical step size $\bar\delta$. (d)~When an unseen obstacle blocks the agent, the observed state differs from the prediction; \ours{} raises the cost of the blocked edges and replans.}
\label{fig:approach}
\end{figure}

\paragraph{Our approach.}
The failure above is not a lack of search effort but a mismatch between the objective and the task: the planner is asked to make the end of a rollout \emph{look like} the goal, and in latent space looking like the goal is not the same as being able to reach it. We therefore change what is fixed. \ours{} poses planning as a boundary-value problem (BVP): both the current state and the goal are fixed, and the planner searches for a chain of latent states that connects them (Figure~\ref{fig:approach}a--b). A detour is then no longer penalized for first moving away from the goal; it is simply a longer chain. We name the planner after hippocampal \emph{preplay}~\citep{dragoi2011preplay}, in which place cells rehearse a route before the animal first runs it; \ours{} likewise rehearses the whole path in latent space before acting.

\paragraph{The key challenge: which latent steps are real?}
A BVP in latent space is only meaningful if every link of the chain can actually be executed, and this is the hard part. The latent space of a world model is not a free space: most straight lines between two latents pass through states that no real image would produce, and latent distance cannot tell a step along a wall from a step through it (on TwoRoom, states 10\,px and 100\,px apart are $1.01\,\dbar$ and $1.17\,\dbar$ apart in latent space). Classical roadmap planners assume a known configuration space and a collision checker~\citep{kavraki1996prm}, and learned topological graphs train a separate reachability estimator~\citep{savinov2018sptm,eysenbach2019sorb}. A frozen pretrained JEPA offers neither, and we may not change its weights or use labels.

\paragraph{Our solution: the frozen world model certifies each step.}
We turn the frozen world model itself into the missing collision checker. A small inverse dynamics model (IDM) $g_\psi(z_i, z_j)$ proposes the action that would take $z_i$ to $z_j$; the frozen world model executes this action in imagination; and the miss, measured in units of the typical step size $\dbar$, is the \emph{feasibility score} $c(z_i, z_j)$ (Figure~\ref{fig:approach}c). The two models check each other: the IDM always outputs \emph{some} action, but only for a real step does the world model confirm that this action lands on the target. To make this check sharp, we train the IDM through the frozen world model, so that its actions are judged by where they lead rather than by how closely they match noisy recorded actions. Without any labels, real steps score around 0.02--0.06, while impossible ones score 25 to 290 times higher.

\paragraph{One test, three capabilities.}
Because the score certifies steps without labels or gradients, the same test supports the whole planner.
\begin{itemize}
  \item \textbf{Composing new routes.} We link the training frames into a graph whose edges are certified steps, including bridges between different trajectories, so the planner can stitch pieces of several trajectories into routes that none of them contains. Planning becomes a shortest-path query, and the IDM turns each step into an action. No gradient passes through the world model, and a plan needs about 50 world-model calls.
  \item \textbf{Detecting what the image does not show.} During execution, a certified step that the agent fails to make is itself evidence of an obstacle. When the observed state falls short of the prediction by more than almost any error seen in training and the agent has nearly stopped, we raise the cost of the edges into the blocked region and plan again (Figure~\ref{fig:approach}d). This needs no labels or retraining and works even for obstacles that are invisible in the image.
  \item \textbf{Transferring across world models.} The test queries the world model only as a black box, so \ours{} attaches unchanged to frozen models trained with different objectives (Section~\ref{subsec:transfer}).
\end{itemize}

\begin{figure}[t]
\centering
\includegraphics[width=\textwidth]{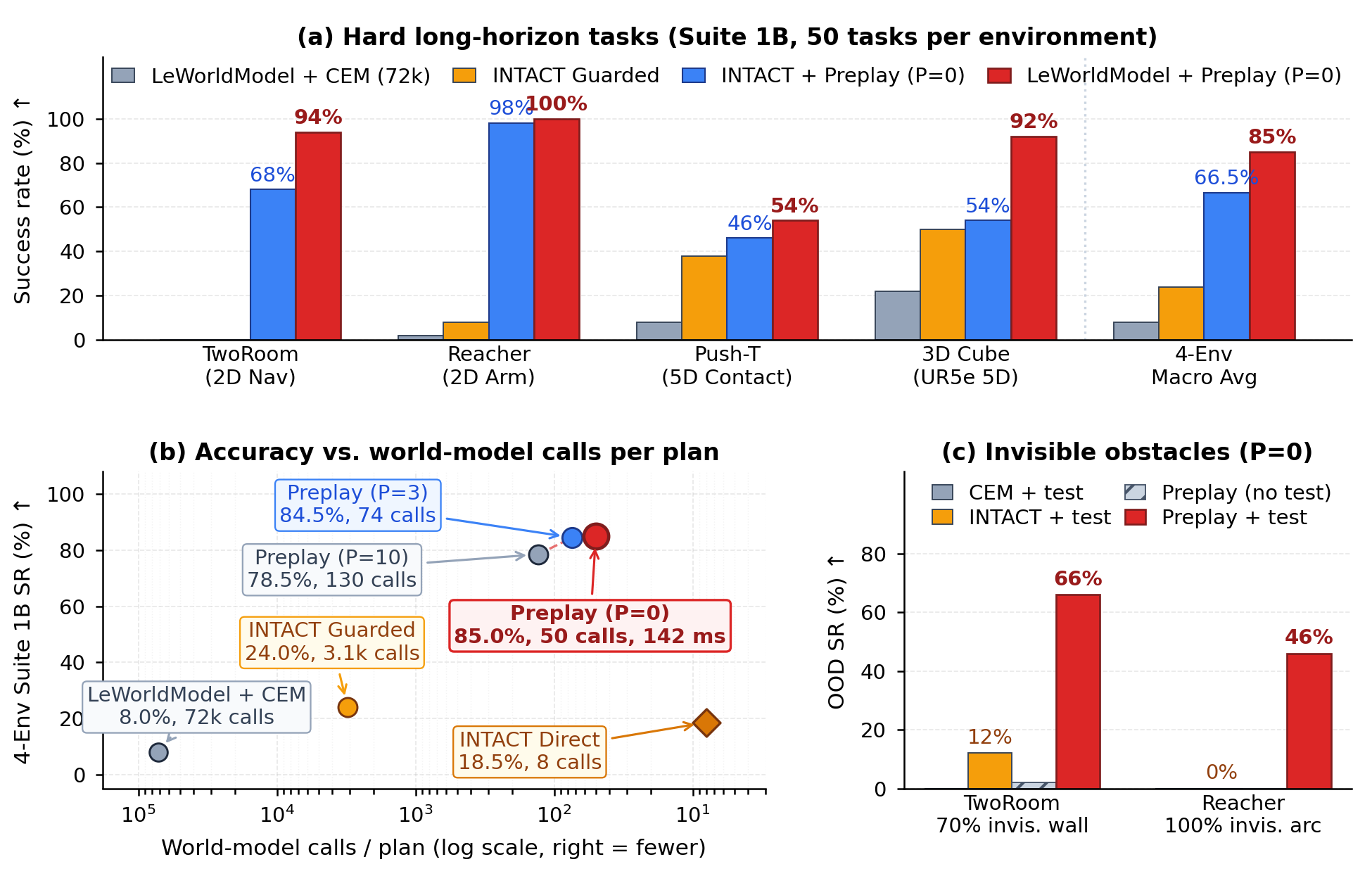}
\caption{\textbf{Summary of results on frozen world models.} (a)~Success on hard long-horizon tasks (Suite~1B, 50 tasks per environment). \lewm{} with our planner ($P{=}0$) reaches 85.0\% on average, against 8.0\% for \lewm{}+CEM and 24.0\% for the better \intact{} planner. The same zero-gradient planner on frozen \intact{} models reaches 66.5\%. (b)~Accuracy versus world-model calls per plan for all planners. \ours{} without gradient refinement ($P{=}0$) is the most accurate (85.0\%) with 50 calls per plan, against 72,000 for CEM and 3,088 for \intact{} Guarded. \intact{} Direct needs no search (8 calls) but reaches only 18.5\%. (c)~Invisible obstacles: adding our surprise test to CEM or to \intact{} does not help; combined with the graph planner ($P{=}0$) it raises success to 66\% (TwoRoom) and 46\% (Reacher).}
\label{fig:teaser}
\end{figure}

Figure~\ref{fig:teaser} summarizes the main results.

\paragraph{Main comparison.}
Our central question is whether a plug-in planner on an unchanged world model can beat a method that rebuilds the world model around its planner. We therefore compare \lewm{}+\ours{}, where the \lewm{} weights stay frozen and only our 1.5\,MB IDM is added, against \intact{}, which trains the same JEPA architecture from scratch together with a goal-conditioned actor. We also compare against the existing planners for \lewm{}: CEM, IVP-Adam, and IVP-LBFGS. All methods are evaluated on the same tasks with the same budgets, and \ours{} uses one configuration for all environments. As a separate check that \ours{} is not tied to the \lewm{} weights, we also attach it to the frozen world models of \intact{} (Section~\ref{subsec:transfer}).

\paragraph{Contributions.}
\begin{enumerate}
  \item \textbf{A plug-in boundary-value planner for frozen JEPA world models.} \ours{} plans on a graph of executable latent transitions and recovers actions with an IDM. On hard long-horizon tasks in four environments, it reaches 85.0\% average success, compared with 8.0\% for \lewm{}+CEM and 24.0\% for \intact{}, with about 1,400$\times$ fewer world-model calls than CEM. It also works unchanged on the frozen world models of \intact{} (Section~\ref{subsec:transfer}).
  \item \textbf{Label-free replanning around unexpected obstacles.} A simple surprise test, calibrated automatically on training data, detects collisions with obstacles that are not visible in the image. Combined with the graph planner under the same zero-gradient ($P{=}0$) configuration, it raises success from 2\% to 66\% (TwoRoom), from 0\% to 42\% (TwoRoom compound doorway + glass), and from 0\% to 46\% (Reacher). We show that the surprise test alone does not help existing planners: the graph is what makes the detour possible.
  \item \textbf{A benchmark for long-horizon and out-of-distribution planning.} Standard evaluation tasks on these environments are short and nearly saturated. We release 13 seeded test suites (650 held-out tasks) covering detours, visible and invisible obstacles, and changed physical parameters, each checked against a fixed list of validity conditions.
\end{enumerate}

\section{Setup and Notation}
\label{sec:setup}

\paragraph{Frozen world model.}
We assume a pretrained world model with an image encoder $E$ and a predictor $\Phi$. The encoder maps an image $I_t$ to a latent vector $z_t = E(I_t) \in \mathbb{R}^{D}$ ($D = 192$ in all models we use). The predictor maps the latent history and an action to the next latent, $\hat{z}_{t+1} = \Phi(z_{\le t}, a_{\le t})$. Following the benchmark convention, one action $a_t$ is a block of $F = 5$ low-level actions executed in a row. These are the original settings of \lewm{}~\citep{maes2026lewm}, which \intact{}~\citep{sun2026intact} also uses; we keep them unchanged. We never update $E$ or $\Phi$.

\paragraph{Data.}
We use only the unlabeled trajectories $\{(I_t, a_t)\}$ that the world model was trained on. We do not use rewards, object positions, obstacle masks, or a pixel decoder.

\paragraph{Task.}
At test time the agent receives the current image and a goal image, and must reach the goal within a step budget. It plans in a receding-horizon loop: plan $H$ actions, execute the first few, observe, and plan again.

\paragraph{Step size.}
Different world models produce latents of very different scales. To make every threshold in this paper independent of the model and the environment, we measure distances in units of the typical one-step change,
\begin{equation}
  \dbar = \operatorname{median}_t \, \lVert z_{t+1} - z_t \rVert_2 ,
\label{eq:dbar}
\end{equation}
computed once on the training data. Across the eight frozen models we test (one \lewm{} and one \intact{} model per environment), $\dbar$ ranges from 5.0 to 17.2.

\section{Method}
\label{sec:method}

\ours{} has three parts: an inverse dynamics model that defines the feasibility score (Section~\ref{subsec:idm}), a graph planner built on that score (Section~\ref{subsec:planner}), and a surprise test that edits the graph when the world does not behave as predicted (Section~\ref{subsec:surprise}). Algorithm~1 summarizes the full loop. All parts use one shared configuration across environments and world models (Appendix~\ref{app:hparams}).

\subsection{Inverse dynamics and the feasibility score}
\label{subsec:idm}

\paragraph{Inverse dynamics model.}
The IDM $g_\psi(z_t, z_{t+1})$ takes two consecutive latents and predicts the action block that connects them. It is a three-layer MLP (384 hidden units, 1.5\,MB) with input $[z_t,\; z_{t+1},\; z_{t+1} - z_t]$. Training takes between 11 and 128 seconds on one GPU (excluding one-time dataset frame encoding).

A plain regression loss on the actions works poorly here. Within one action block, the five low-level actions contain a lot of random exploration noise that has little effect on the outcome (on TwoRoom, about 75\% of their variance). An IDM trained only to match these actions receives a loss dominated by this unpredictable jitter, which gives little signal about the net effect of the block. We therefore train with four terms:
\begin{equation}
\begin{aligned}
  \mathcal{L}_{\text{IDM}}
  ={}& \underbrace{0.5\,\lVert \hat{a} - a \rVert_2^2}_{\text{match actions}}
  \;+\; \underbrace{1.0\,\lVert \bar{\hat{a}} - \bar{a} \rVert_2^2}_{\text{match block mean}}
  \;+\; \underbrace{0.15\,\tfrac{1}{F-1}\textstyle\sum_{s} \lVert \hat{a}_{s+1} - \hat{a}_{s} \rVert_2^2}_{\text{smooth within block}} \\
  &+\; \underbrace{1.0\,\frac{\lVert \Phi(z_t, \operatorname{clip}(\hat{a})) - z_{t+1} \rVert_2^2}{\dbar^2}}_{\text{the action must reach } z_{t+1} \text{ under } \Phi} ,
\end{aligned}
\label{eq:idm}
\end{equation}
where $\hat{a} = g_\psi(z_t, z_{t+1})$, $\bar{a}$ is the mean action of a block, and $\operatorname{clip}$ restricts actions to the range seen in training. The last term is the important one: it asks that the predicted action, when passed through the frozen world model, actually produces $z_{t+1}$. This ties the IDM to the specific world model it will be used with.

\paragraph{Feasibility score.}
For any two latents $z_i$ and $z_j$ we define
\begin{equation}
  c(z_i, z_j) = \frac{\lVert \Phi\big(z_i, \operatorname{clip}(g_\psi(z_i, z_j))\big) - z_j \rVert_2^2}{\dbar^2} .
\label{eq:cycle}
\end{equation}
In words: ask the IDM how to get from $z_i$ to $z_j$, ask the world model where that action leads, and measure the miss. A small value means the step can be executed in one action block. On held-out data, real one-step transitions score between 0.015 and 0.065, while random pairs score 25 to 291 times higher (Appendix~\ref{app:probes}). We use a single threshold, $c < 0.25$, everywhere in the paper.

\begin{zkey}[Why not use plain latent distance]
Latent distance does not say whether a step is possible. Two images on opposite sides of a wall can have nearby latents, and in 192 dimensions most distances look alike: on TwoRoom, two states 10 pixels apart are $1.01\,\dbar$ apart in latent space, while two states 100 pixels apart are only $1.17\,\dbar$ apart. The feasibility score asks the world model itself whether the step can be made.
\end{zkey}

\subsection{Planning on a graph of feasible transitions}
\label{subsec:planner}

\begin{figure}[t]
\centering
\resizebox{0.78\textwidth}{!}{\input{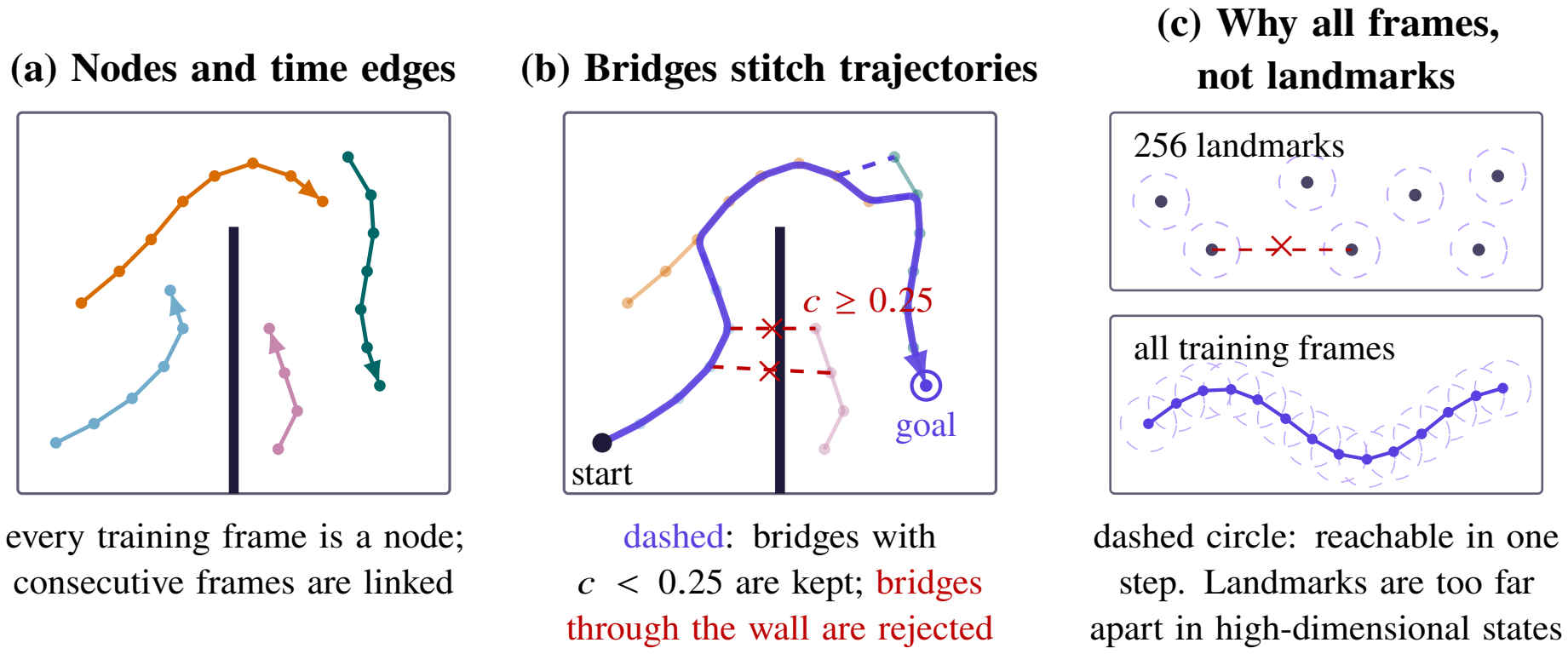}}
\caption{\textbf{Building the transition graph.} (a)~Every training frame becomes a node, and consecutive frames of the same trajectory are linked by time edges. (b)~Bridge edges connect nearby nodes of different trajectories if they pass the feasibility test ($c<0.25$); bridges through the wall fail the test and are discarded. Bridges let the planner stitch pieces of several trajectories into a route that no single trajectory contains (violet). (c)~A small set of landmarks is too sparse when the state has many degrees of freedom: no two landmarks are within one step of each other (dashed circles), so no edge passes the test. Using all training frames keeps consecutive nodes one step apart.}
\label{fig:graph}
\end{figure}

\paragraph{Building the graph (once, offline).}
The nodes are the latents of all training frames (9.5k to 33k per environment). The edges come from two sources:
\begin{enumerate}
  \item every observed transition $z_t \to z_{t+1}$ in the training trajectories, and
  \item ``bridges'' between different trajectories: for each node, its 16 nearest neighbours (within $3\dbar$) that pass the feasibility test $c < 0.25$.
\end{enumerate}
Each edge gets weight $1 + c$. The bridges are what allow the planner to combine pieces of different trajectories into new routes (Figure~\ref{fig:graph}a--b). The resulting graphs have between 113k and 555k edges and take 1.1 to 3.6 seconds to build on one GPU.

We use all training frames as nodes rather than a small set of landmarks for a practical reason. In the 2D environments, 256 well-spread landmarks are enough to cover the space. In Push-T and the 3D cube task, the state has more degrees of freedom, and 256 landmarks are so far apart that \emph{none} of the $256 \times 16$ candidate edges passes the feasibility test (Figure~\ref{fig:graph}c).

\begin{figure}[t]
\centering
\resizebox{\textwidth}{!}{\input{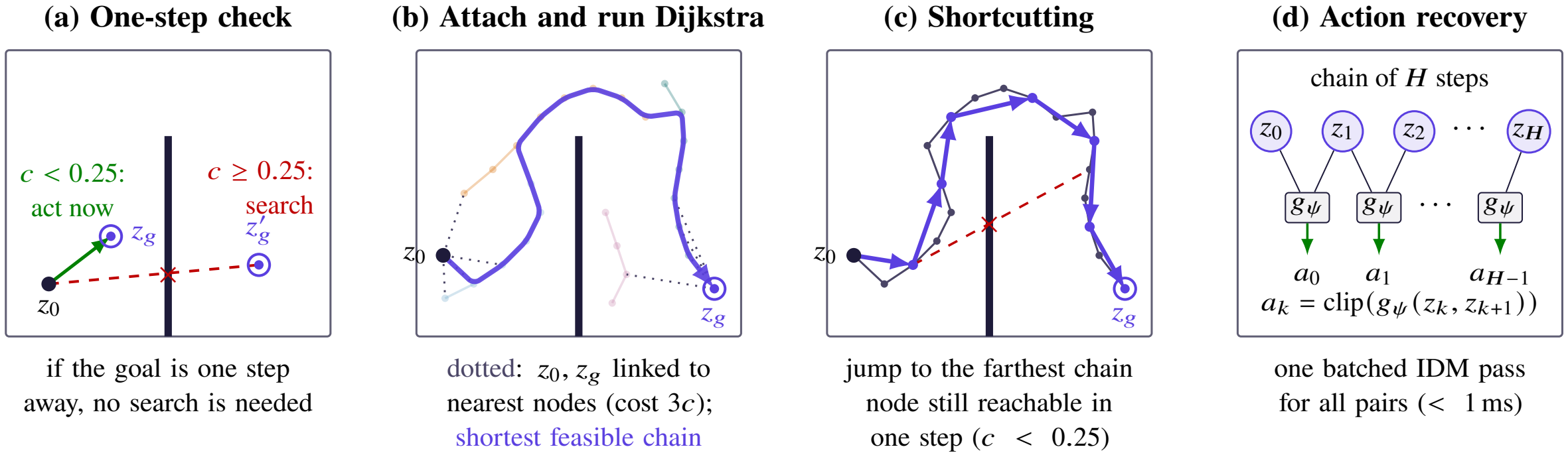}}
\caption{\textbf{Answering a query.} (a)~If the goal is reachable in one step ($c<0.25$), \ours{} acts directly; otherwise it searches the graph. (b)~The current latent $z_0$ and the goal $z_g$ are linked to their nearest graph nodes, and Dijkstra's algorithm returns the cheapest chain in which every step is feasible. (c)~Shortcutting replaces runs of small data steps by the longest jumps that still pass the feasibility test; jumps through the wall fail it. (d)~The IDM turns each consecutive pair of latents into an action, for all pairs in one batched pass.}
\label{fig:query}
\end{figure}

\paragraph{Answering a query.}
Given the current latent $z_0$ and the goal latent $z_g$ (Figure~\ref{fig:query}):
\begin{enumerate}
  \item If $c(z_0, z_g) < 0.25$, the goal is one step away; we skip the search.
  \item Otherwise, we connect $z_0$ and $z_g$ to their 12 nearest graph nodes, with edge cost $3\,c$, and run Dijkstra's algorithm. The result is a chain of latents from $z_0$ to $z_g$ in which every step is feasible.
  \item \textbf{Shortcutting.} Chains taken from data contain many small steps. Starting from $z_0$, we jump to the farthest node further along the chain that is still reachable in one step ($c < 0.25$), and repeat.
  \item \textbf{Action recovery.} We cut or pad the chain to $H$ steps and apply the IDM to every consecutive pair, $a_k = \operatorname{clip}\big(g_\psi(z_k, z_{k+1})\big)$. This is one batched forward pass of a small MLP and takes less than a millisecond.
\end{enumerate}

\paragraph{Optional gradient refinement.}
One can further refine the recovered actions with $P$ steps of Adam through the world model, minimizing the distance to the planned chain and to the goal. We call $P$ the number of \emph{polish} steps. Our default is $P = 0$: on average it is both more accurate and much faster than refining (Section~\ref{subsec:polish}).

\subsection{Replanning when the world surprises the model}
\label{subsec:surprise}

\begin{figure}[t]
\centering
\resizebox{\textwidth}{!}{\input{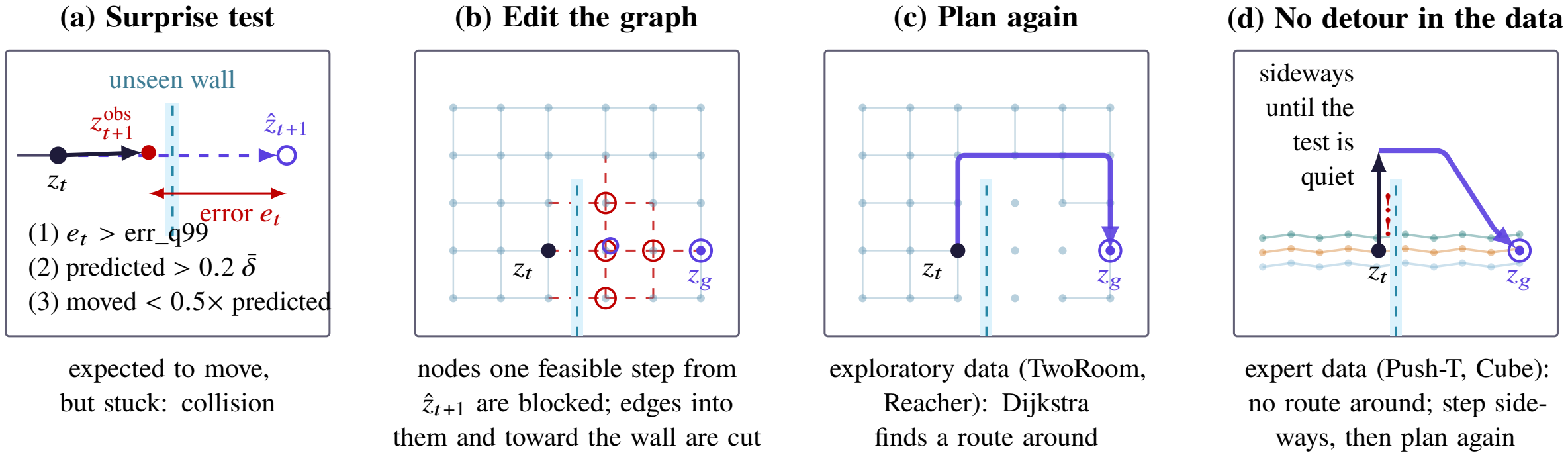}}
\caption{\textbf{Replanning after a surprise.} (a)~The world model predicts a move to $\hat z_{t+1}$, but an unseen wall stops the agent: the prediction error is unusually large and the agent moved less than half as far as predicted, so the surprise test (Eq.~\ref{eq:q99}) fires. (b)~Nodes one feasible step from $\hat z_{t+1}$ are marked as blocked, and the edges into them and those leaving the current neighbourhood toward the wall are penalized. For clarity they are drawn as removed; \ours{} raises their cost. (c)~With exploratory data, the edited graph still contains a route around the wall, and Dijkstra finds it. (d)~With expert data, all trajectories go straight to the goal; the agent moves sideways until the test stops firing, then plans again.}
\label{fig:surprise}
\end{figure}

A world model trained without obstacles predicts that the agent moves freely. When the agent hits an unexpected obstacle, especially one that cannot be seen in the image, the observed next state differs from the prediction. We use this difference as a collision signal (Figure~\ref{fig:surprise}).

\paragraph{Surprise test.}
After executing action $a_t$, we compute the normalized prediction error $e_t = \lVert z^{\text{obs}}_{t+1} - \hat{z}_{t+1} \rVert_2^2 / \dbar^2$. We declare a collision when three conditions hold:
\begin{equation}
  e_t > \qnn
  \qquad\text{and}\qquad
  \lVert \hat{z}_{t+1} - z_t \rVert_2 > 0.2\,\dbar
  \qquad\text{and}\qquad
  \lVert z^{\text{obs}}_{t+1} - z_t \rVert_2 < 0.5\,\lVert \hat{z}_{t+1} - z_t \rVert_2 .
\label{eq:q99}
\end{equation}
In words: the prediction error is unusually large, the model expected a real move, and the agent moved less than half as far as expected. Here \qnn{} is the 99th percentile of $e_t$ on held-out training transitions, so it is set automatically for each model and environment. The second and third conditions require the agent to be stuck, not just slower than expected. This distinguishes a solid obstacle from a change in physical parameters, such as a heavier object, which also raises prediction error. On heavier-object suites, the test fires rarely (0.18 times per episode on $2\times$ Push-T and 0.48 on $2.5\times$ Cube) and leaves task success completely unchanged.

\paragraph{Editing the graph.}
When a collision is detected, we raise the cost of the graph edges that lead into the blocked region, then plan again. To find the blocked region we again use the feasibility score instead of latent distance, which (as noted above) cannot tell nearby from far states in 192 dimensions; pruning a Euclidean ball around the collision removes more than 95\% of all edges. Specifically, we mark as blocked the nodes that are one feasible step from the predicted (but not reached) next state, and penalize (a)~edges into those nodes and (b)~edges that leave the current neighbourhood in the blocked direction (cosine similarity of their mean action with the blocked action above 0.3).

\paragraph{When the data has no detours.}
On TwoRoom and Reacher the training data is exploratory, so the edited graph usually contains another route. On Push-T and the cube task, the training data consists of expert demonstrations that go straight to the goal, so there may be no alternative route in the graph at all. In that case the agent moves sideways, perpendicular to the blocked direction (keeping the gripper closed in 3D), until the surprise test no longer fires, and then returns to the normal planner.

\begin{ztitled}{Algorithm 1: \ours{} planning loop on a frozen world model}
\small
\textbf{Given:} frozen encoder $E$ and predictor $\Phi$; trained IDM $g_\psi$; statistics $\dbar$, action range, and \qnn{} from training data; transition graph $\mathcal{G}$ with edge weights $w$; goal image $I_g$; horizon $H$; number of actions executed per plan $R$.
\begin{enumerate}[leftmargin=1.6em,itemsep=1pt]
  \item $z_g \leftarrow E(I_g)$; \; $\tilde{w} \leftarrow w$.
  \item \textbf{repeat until} the goal is reached or the budget is used up:
  \begin{enumerate}[leftmargin=1.4em,itemsep=1pt]
    \item $z_0 \leftarrow E(I_{\text{current}})$.
    \item If $c(z_0, z_g) < 0.25$: chain $\leftarrow (z_0, z_g)$. Otherwise: chain $\leftarrow$ Dijkstra on $(\mathcal{G}, \tilde{w})$ from $z_0$ to $z_g$, then shortcut.
    \item Cut or pad the chain to $H{+}1$ latents; $a_k \leftarrow \operatorname{clip}(g_\psi(z_k, z_{k+1}))$ for $k = 0,\dots,H{-}1$.
    \item For $k = 0, \dots, R{-}1$: predict $\hat{z} \leftarrow \Phi(z_k, a_k)$; execute $a_k$; observe $z^{\text{obs}} \leftarrow E(I_{\text{next}})$. If Eq.~\ref{eq:q99} holds, update $\tilde{w}$ around the blocked step (or start a sideways detour if the graph has no alternative) and replan immediately.
  \end{enumerate}
\end{enumerate}
\end{ztitled}

\section{A Benchmark for Hard and Out-of-Distribution Planning}
\label{sec:benchmark}

The standard evaluation protocol for these environments picks a start frame and a goal frame 25 steps later in the same trajectory. These tasks are short and almost always convex: existing planners already reach 90--100\% on most of them, and on the cube task 38.4\% of the pairs start within the 4\,cm success radius. They cannot tell good long-horizon planners from bad ones.

We therefore built 13 additional test suites with 50 held-out tasks each (Table~\ref{tab:bench}). They cover five kinds of difficulty: long detours, a visible new obstacle, invisible obstacles, a combination of detour and invisible obstacle, and changed physical parameters. Each suite is defined by a random seed and a small JSON file (0.91\,MB for all 13) and runs through a thin wrapper around the original environments, so no large dataset download is needed.

Every released suite passes five checks:
(1)~no obstacle overlaps the agent, gripper, or object at the start;
(2)~every task requires substantial motion ($\ge$50\,px or 0.5\,rad on Push-T, $\ge$18\,cm on the cube task);
(3)~all tasks come from trajectories not used to train the IDM or build the graph;
(4)~nominal planners fail on the obstacle suites, and a longer horizon ($H = 14$) does not rescue the baselines on the detour suites, so failures are not caused by a short horizon; and
(5)~start, goal, and obstacle placement are inspected visually.
Appendix~\ref{app:suites} lists the exact parameters.

\begin{table}[t]
\centering
\caption{\textbf{The 13 test suites} (50 held-out tasks each, 650 in total). ``Visible?'' states whether the change shows up in the image.}
\label{tab:bench}
\small
\begin{tabular}{@{}p{0.2\linewidth}p{0.09\linewidth}p{0.62\linewidth}@{}}
\toprule
\textbf{Difficulty} & \textbf{Visible?} & \textbf{Suites} \\
\midrule
Long detour (Suite 1B, 4 suites) & -- &
TwoRoom: goal in the other room, path through the door (up to 340\,px). Reacher: $150^\circ$ swing to the opposite quadrant. Push-T: push and rotate the block (start-goal offset 60). Cube: pick and place $\ge$18\,cm away (median 24.5\,cm). \\
\addlinespace
New visible obstacle (1 suite) & Yes &
TwoRoom: a red wall covering 70\% of a room's width. \\
\addlinespace
Invisible obstacle (4 suites) & No &
TwoRoom: invisible glass wall covering 70\% of the width. Reacher: invisible glass arc blocking the outer path. Push-T: invisible $84{\times}20$\,px bar in the pushing path. Cube: invisible 40\,cm-tall wall between start and goal. \\
\addlinespace
Detour + invisible obstacle (1 suite) & No &
TwoRoom: goal in the other room and an invisible glass wall in front of the door, leaving a 33\,px gap. \\
\addlinespace
Changed physics (3 suites) & No &
Reacher: $2\times$ joint damping. Push-T: $2\times$ block mass. Cube: $2.5\times$ cube mass. \\
\bottomrule
\end{tabular}
\end{table}

\section{Experiments}
\label{sec:exp}

\paragraph{Environments and world models.}
We use the four environments of the \texttt{stable-worldmodel} benchmark~\citep{maes2026swm}: TwoRoom (2D navigation), Reacher (two-joint arm driven by torques), Push-T (pushing a T-shaped block), and Cube (3D pick-and-place with a six-joint UR5e arm). For each environment we use the officially released, frozen \lewm{} weights~\citep{maes2026lewm} and \intact{} weights~\citep{sun2026intact}. All methods on the same world model share the encoder, predictor, action ranges, evaluation budget, and held-out tasks.

\paragraph{Baselines.}
On \lewm{} we compare against three zero-training single-end shooting planners: the official \texttt{stable-worldmodel} CEM solver (\texttt{CEMSolver}, 300 samples, 30 iterations), the official \texttt{stable-worldmodel} AdamW gradient solver (\texttt{GradientSolver}, 100 samples, 30 steps, lr 0.1), and a 16-restart L-BFGS shooting baseline (IVP-LBFGS). Our main comparison is \intact{}~\citep{sun2026intact}, which builds the planner into the world model: it trains the same JEPA architecture from scratch together with a goal-conditioned actor. We use its two official planners verbatim from the \intact{} repository: \emph{Direct}, which applies the learned actor, and \emph{Guarded} (\texttt{GuardedCEMSolver}), which adds a local CEM search around the actor's output.

\paragraph{Naming.}
We write each method as \emph{world model + planner}, for example \lewm{}+CEM or \intact{}+Ours. ``Ours ($P{=}k$)'' means our planner with $k$ polish steps.

\paragraph{Metrics.}
Success rate (SR) over 50 tasks per suite; final distance to the goal; the number of world-model calls (NFE) per plan; and planning time per plan, measured on one RTX 6000 Ada GPU.

\subsection{Main result: planning on frozen \lewm{}}
\label{subsec:main}

Table~\ref{tab:main} reports two sets of tasks per environment: the standard short tasks (Suite~1A) and our long-detour tasks (Suite~1B).

\paragraph{Standard tasks (Suite 1A).}
Without polish ($P{=}0$), our planner reaches 95.5\% on average—scoring 100.0\% on TwoRoom, Reacher, and Cube (including 100.0\% on the 32 non-trivial Cube tasks starting $>4$\,cm from the goal, versus 50.0\% for CEM) with only 27 world-model calls per plan ($1{,}682\times$ fewer than CEM). Adding 10 polish steps raises Push-T from 82.0\% to 92.0\% (96.5\% average, beating every \lewm{} shooting baseline in every environment). The \intact{} planners, which use their own world models, score 97.5\% (Direct) and 95.5\% (Guarded) on these short tasks; they are well suited to near-straight-line goals.

\begin{figure}[p]
\centering
\includegraphics[width=\textwidth]{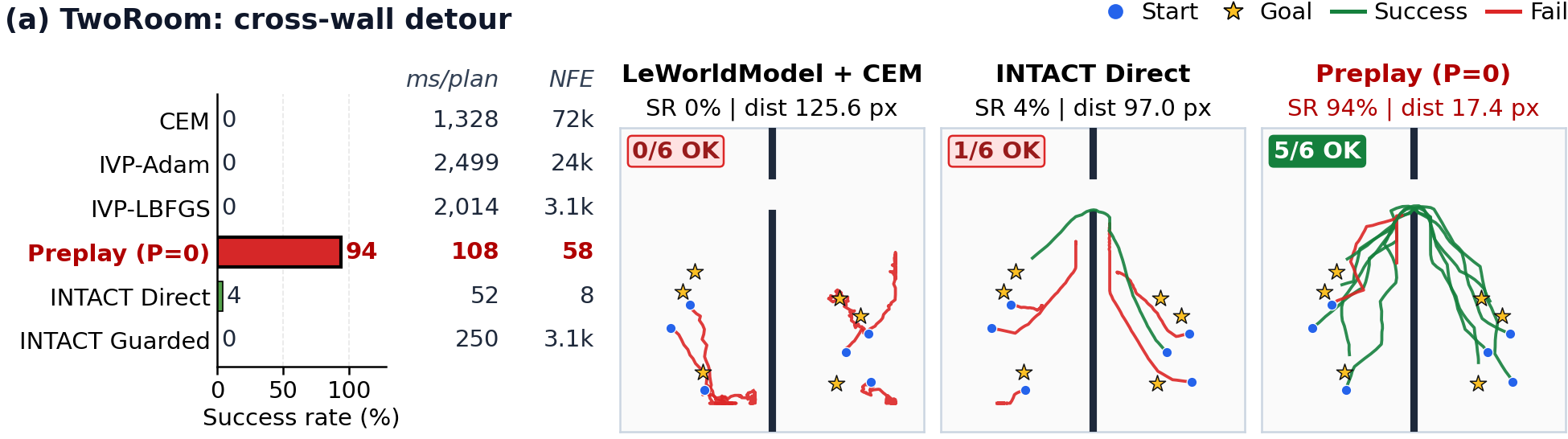}\\[3pt]
\includegraphics[width=\textwidth]{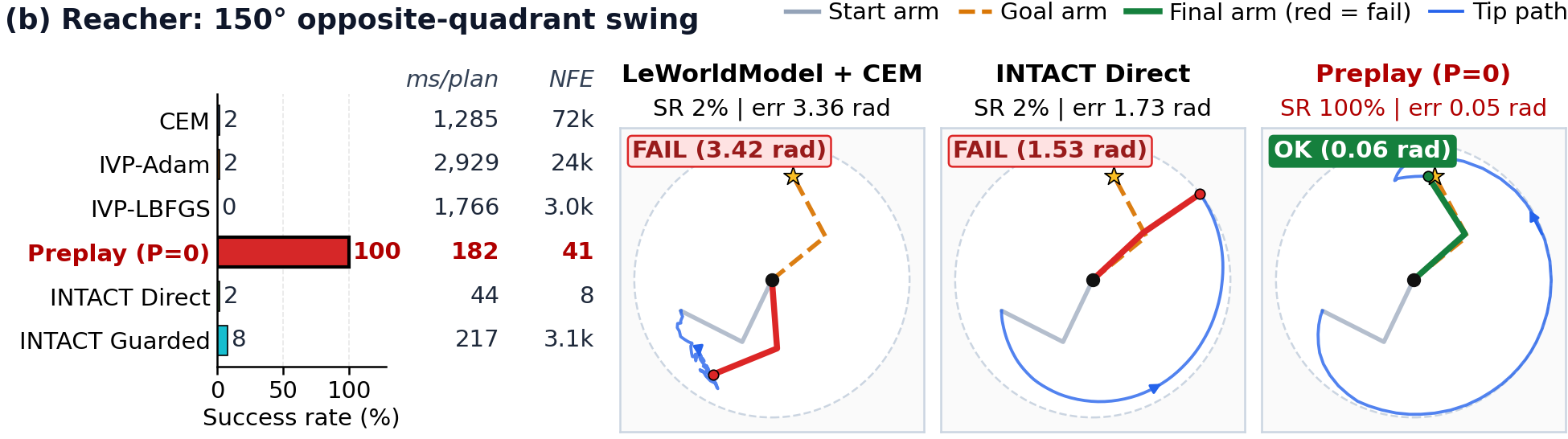}\\[3pt]
\includegraphics[width=\textwidth]{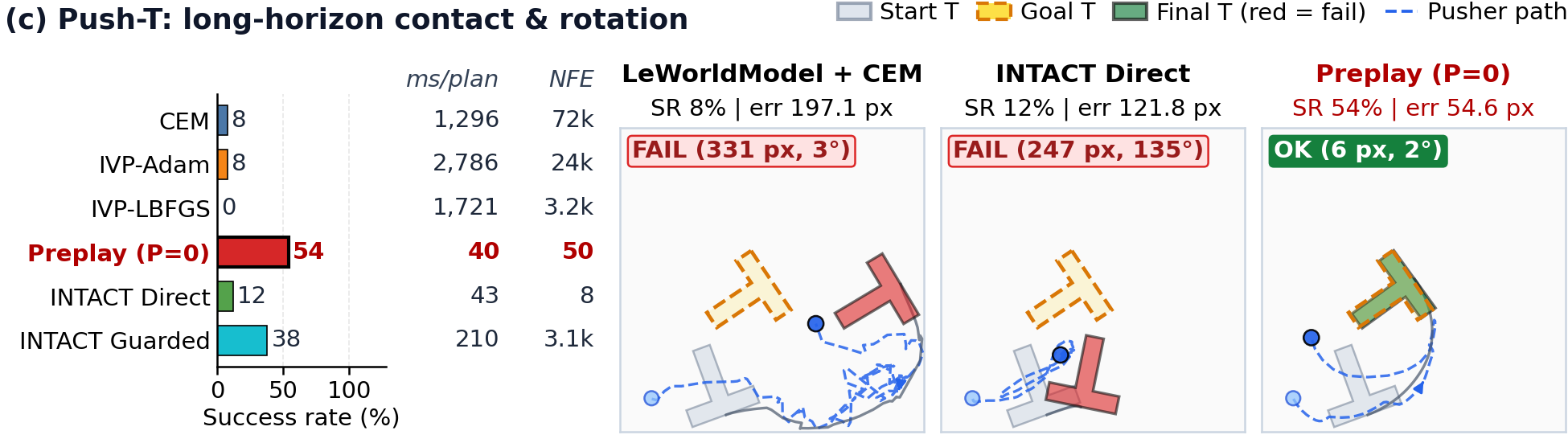}\\[3pt]
\includegraphics[width=\textwidth]{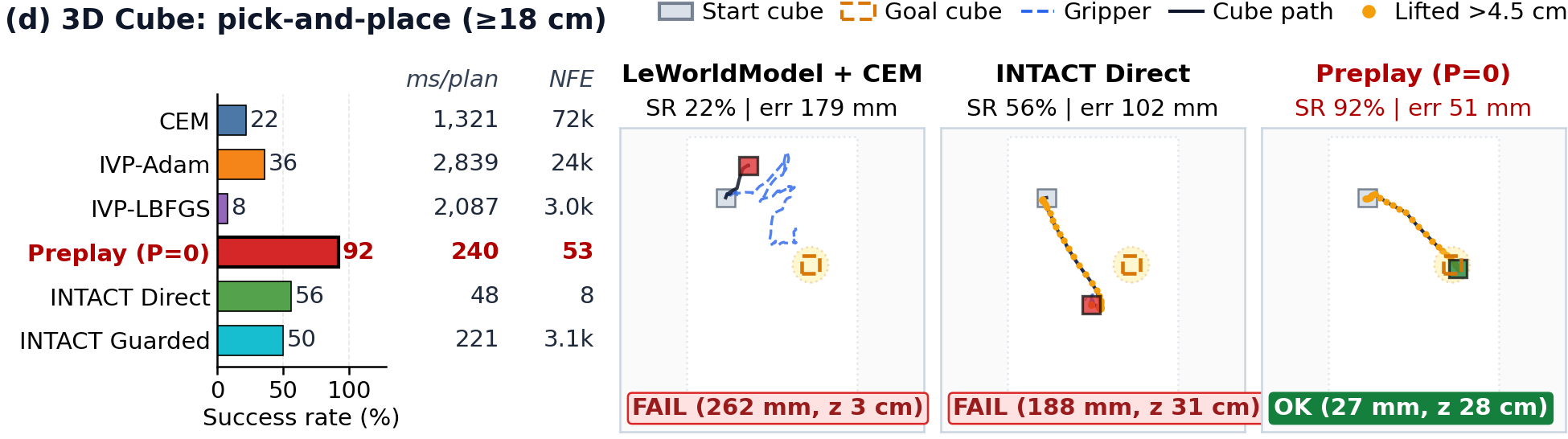}
\caption{\textbf{Per-environment results and example trajectories on the long-detour tasks} (Suite~1B, frozen \lewm{}, unified $P{=}0$). (a)~TwoRoom, (b)~Reacher, (c)~Push-T, (d)~3D Cube. Each row shows all six methods' success rates, solve times, and world-model calls beside three representative trajectories: shooting planners stop at the nearest point to the goal on the wrong side of an obstacle, while \ours{} ($P{=}0$) follows a path through the door, swings the arm the long way, rotates and pushes the block, or completes the 3D pick-and-place.}
\label{fig:suite1b}
\end{figure}

\paragraph{Long-detour tasks (Suite 1B).}
Here all single-end planners fail: the averages are 8.0\% (CEM), 11.5\% (IVP-Adam), and 2.0\% (IVP-LBFGS). The \intact{} actors reach 18.5\% (Direct) and 24.0\% (Guarded). Our planner without polish reaches 85.0\% on average and is the best method in every environment. It uses about 50 world-model calls per plan, against 72,000 for CEM. Figure~\ref{fig:suite1b} shows typical trajectories.

\paragraph{Is the horizon too short for the baselines?}
On the TwoRoom detour tasks we gave every baseline a horizon of $H = 14$, long enough to cover the longest path in a single plan (126,000 world-model calls and 1.8\,s per plan for CEM, and 4.8\,s for IVP-Adam). CEM, IVP-Adam, and IVP-LBFGS still scored 0.0\%, and \intact{} 4.0\%. The baselines fail because of local minima, not because of the horizon.

\begin{table}[t]
\centering
\caption{\textbf{Success rate on frozen world models} (50 held-out tasks per row). Suite~1A: standard short tasks (start-goal offset 25, horizon $H{=}5$). Suite~1B: long-detour tasks ($H{=}8$). Numbers in parentheses are the final distance to the goal. The last column gives the world-model calls per plan of our default $P{=}0$ planner and the reduction relative to CEM. All $P{=}0$ rows use the unified all-frame sparse graph across all four environments (original $P{=}10$ runs on 2D used 256 landmarks; Table~\ref{tab:polish} gives $P{=}10$ on the unified all-frame graph). Best result per row in bold.}
\label{tab:main}
\small
\setlength{\tabcolsep}{2.2pt}
\begin{tabular}{@{}l ccc cc cc c@{}}
\toprule
& \multicolumn{3}{c}{\lewm{}+shooting} & \multicolumn{2}{c}{\lewm{}+Ours} & \multicolumn{2}{c}{\intact{} (own model)} & \\
\cmidrule(lr){2-4} \cmidrule(lr){5-6} \cmidrule(lr){7-8}
\textbf{Environment} & CEM & \begin{tabular}[b]{@{}c@{}}IVP-\\Adam\end{tabular} & \begin{tabular}[b]{@{}c@{}}IVP-\\LBFGS\end{tabular} & $P{=}10$ & $P{=}0$ & Direct & Guarded & \textbf{NFE (vs.\ CEM)} \\
\midrule
\multicolumn{9}{@{}l}{\emph{Suite 1A: standard short tasks}} \\
TwoRoom & 86.0 & 94.0 & 80.0 & \textbf{100.0} (13.3\,px) & \textbf{100.0} (13.2\,px) & \textbf{100.0} & \textbf{100.0} & 25 ($1{,}832\times$) \\
Reacher & 92.0 & 66.0 & 78.0 & \textbf{100.0} (0.045\,rad) & \textbf{100.0} (0.048\,rad) & \textbf{100.0} & 92.0 & 14 ($3{,}307\times$) \\
Push-T  & 88.0 & 84.0 & 56.0 & \textbf{92.0} (23.1\,px) & 82.0 (33.8\,px) & 90.0 & 90.0 & 37 ($1{,}217\times$) \\
Cube    & 68.0 & 66.0 & 44.0 & 94.0 (35.7\,mm) & \textbf{100.0} (23.7\,mm) & \textbf{100.0} & \textbf{100.0} & 32 ($1{,}416\times$) \\
\textbf{Average} & 83.5 & 77.5 & 64.5 & 96.5 & 95.5 & \textbf{97.5} & 95.5 & 27 ($1{,}682\times$) \\
\midrule
\multicolumn{9}{@{}l}{\emph{Suite 1B: long-detour tasks}} \\
TwoRoom & 0.0 & 0.0 & 0.0 & \textbf{96.0} (15.8\,px) & 94.0 (14.8\,px) & 4.0 & 0.0 & 58 ($1{,}248\times$) \\
Reacher & 2.0 & 2.0 & 0.0 & 98.0 (0.044\,rad) & \textbf{100.0} (0.043\,rad) & 2.0 & 8.0 & 41 ($1{,}769\times$) \\
Push-T  & 8.0 & 8.0 & 0.0 & 46.0 (53.0\,px) & \textbf{54.0} (51.9\,px) & 12.0 & 38.0 & 50 ($1{,}451\times$) \\
Cube    & 22.0 & 36.0 & 8.0 & 80.0 (78.3\,mm) & \textbf{92.0} (50.9\,mm) & 56.0 & 50.0 & 53 ($1{,}361\times$) \\
\textbf{Average} & 8.0 & 11.5 & 2.0 & 80.0 & \textbf{85.0} & 18.5 & 24.0 & 50 ($1{,}434\times$) \\
\bottomrule
\end{tabular}
\end{table}

\subsection{Does gradient refinement help?}
\label{subsec:polish}

Our planner produces actions without any gradient through the world model. Is it worth refining them with gradient steps afterwards? Table~\ref{tab:polish} compares $P \in \{0, 3, 10\}$ polish steps on the long-detour tasks, with everything else fixed (see Appendix~\ref{app:polish_vis} and Figures~\ref{fig:suite1b_p10}--\ref{fig:suite1b_p10b} for the per-environment $P{=}10$ bar charts and trajectories).

On average, fewer polish steps are better: success rises from 78.5\% ($P{=}10$) to 84.5\% ($P{=}3$) to 85.0\% ($P{=}0$), and planning time falls from 1,064\,ms to 142\,ms. The trend is not the same in every environment. Reacher and Cube improve steadily as polish is removed (Cube: 80\% to 92\%), while TwoRoom and Push-T do best with $P{=}3$.

We believe the reason is that gradient steps through a frozen predictor can find actions that exploit small errors in the model: the predicted trajectory looks better, but the real one does not. The IDM, in contrast, only proposes actions for transitions that appear in or are consistent with the training data. We use $P{=}0$ as the default because it has the highest average success, is 7.5$\times$ faster, and removes three hyperparameters (number of steps, learning rate, loss weights).

\begin{table}[t]
\centering
\caption{\textbf{Effect of gradient refinement} (polish steps $P$) on the long-detour tasks (Suite~1B, frozen \lewm{}, unified all-frame sparse graph across all four environments, 50 tasks per environment). Time is planning time per plan on one RTX 6000 Ada GPU.}
\label{tab:polish}
\small
\begin{tabular}{@{}l ccc ccc ccc@{}}
\toprule
& \multicolumn{3}{c}{$P = 10$} & \multicolumn{3}{c}{$P = 3$} & \multicolumn{3}{c}{$P = 0$ (default)} \\
\cmidrule(lr){2-4} \cmidrule(lr){5-7} \cmidrule(lr){8-10}
\textbf{Environment} & SR & ms & NFE & SR & ms & NFE & SR & ms & NFE \\
\midrule
TwoRoom & 98.0 & 1031 & 136 & \textbf{100.0} & 320 & 80 & 94.0 & \textbf{108} & \textbf{58} \\
Reacher & 90.0 & 931 & 121 & 94.0 & 465 & 66 & \textbf{100.0} & \textbf{182} & \textbf{41} \\
Push-T  & 46.0 & 1248 & 125 & \textbf{58.0} & 271 & 71 & 54.0 & \textbf{40} & \textbf{50} \\
Cube    & 80.0 & 1046 & 137 & 86.0 & 474 & 78 & \textbf{92.0} & \textbf{240} & \textbf{53} \\
\textbf{Average} & 78.5 & 1064 & 130 & 84.5 & 383 & 74 & \textbf{85.0} & \textbf{142} & \textbf{50} \\
\bottomrule
\end{tabular}
\end{table}

\subsection{Plug-and-play check: \ours{} on frozen \intact{} world models}
\label{subsec:transfer}

Our main comparison uses \lewm{}. To check that \ours{} is not tied to the \lewm{} weights, we also attach it to the world models of \intact{}, keeping their weights frozen and setting aside \intact{}'s actor. \intact{} uses the same network architecture as \lewm{}, but its models are trained from scratch with an additional actor loss. The resulting latent spaces differ substantially: the typical step size differs by up to a factor of two between the two model families, and \intact{}'s one-step prediction error on Reacher is 24 times larger. We attached our planner to the frozen \intact{} models without changing any setting. We only trained a new IDM and built a new graph for each model.

Table~\ref{tab:transfer} shows the result on the long-detour tasks under our default $P{=}0$ planner. Our planner raises \intact{}'s average from 24.0\% (its better native planner) to 66.5\% while taking only 104\,ms and 42 world-model calls per plan ($8.6\times$ faster and $+3.0$ points higher than $P{=}10$ at 63.5\% and 893\,ms). The gains are large on TwoRoom (+64 points), Reacher (+90 points, reaching 98\%), and Push-T (+8 points). On Cube our planner beats \intact{}+Guarded (54\% vs.\ 50\%) with $172\times$ fewer world-model calls (18 vs.\ 3,088), and stays within 2 points of \intact{}+Direct (56\%). \intact{}+Ours (66.5\%) remains below \lewm{}+Ours (85.0\%), which suggests that \lewm{}'s latent space, trained purely for prediction, is better suited to graph planning than a latent space shaped by an actor loss.

\begin{table}[t]
\centering
\caption{\textbf{Our default $P{=}0$ planner on frozen \intact{} models} (Suite~1B, 50 tasks per environment, exact same settings as on \lewm{}). ``Feasibility contrast'' is the ratio of the feasibility score of random pairs to that of real transitions; higher means the score separates them better.}
\label{tab:transfer}
\small
\begin{tabular}{@{}l cc ccc c@{}}
\toprule
& \multicolumn{2}{c}{\intact{} native} & \multicolumn{3}{c}{\intact{} + Ours ($P{=}0$)} & \\
\cmidrule(lr){2-3} \cmidrule(lr){4-6}
\textbf{Environment} & Direct & Guarded & SR & Feas.\ contrast & NFE & \textbf{Gain} \\
\midrule
TwoRoom & 4.0 & 0.0 & \textbf{68.0} & $129\times$ & 52 & +64.0 \\
Reacher & 2.0 & 8.0 & \textbf{98.0} & $291\times$ & 38 & +90.0 \\
Push-T  & 12.0 & 38.0 & \textbf{46.0} & $205\times$ & 62 & +8.0 \\
Cube    & \textbf{56.0} & 50.0 & 54.0 & $155\times$ & 18 & $-2.0$ \\
\textbf{Average} & 18.5 & 24.0 & \textbf{66.5} & $195\times$ & 42 & +42.5 \\
\bottomrule
\end{tabular}
\end{table}

\subsection{Unexpected obstacles: what is needed to get around them?}
\label{subsec:ood}

\begin{figure}[t]
\centering
\includegraphics[width=\textwidth]{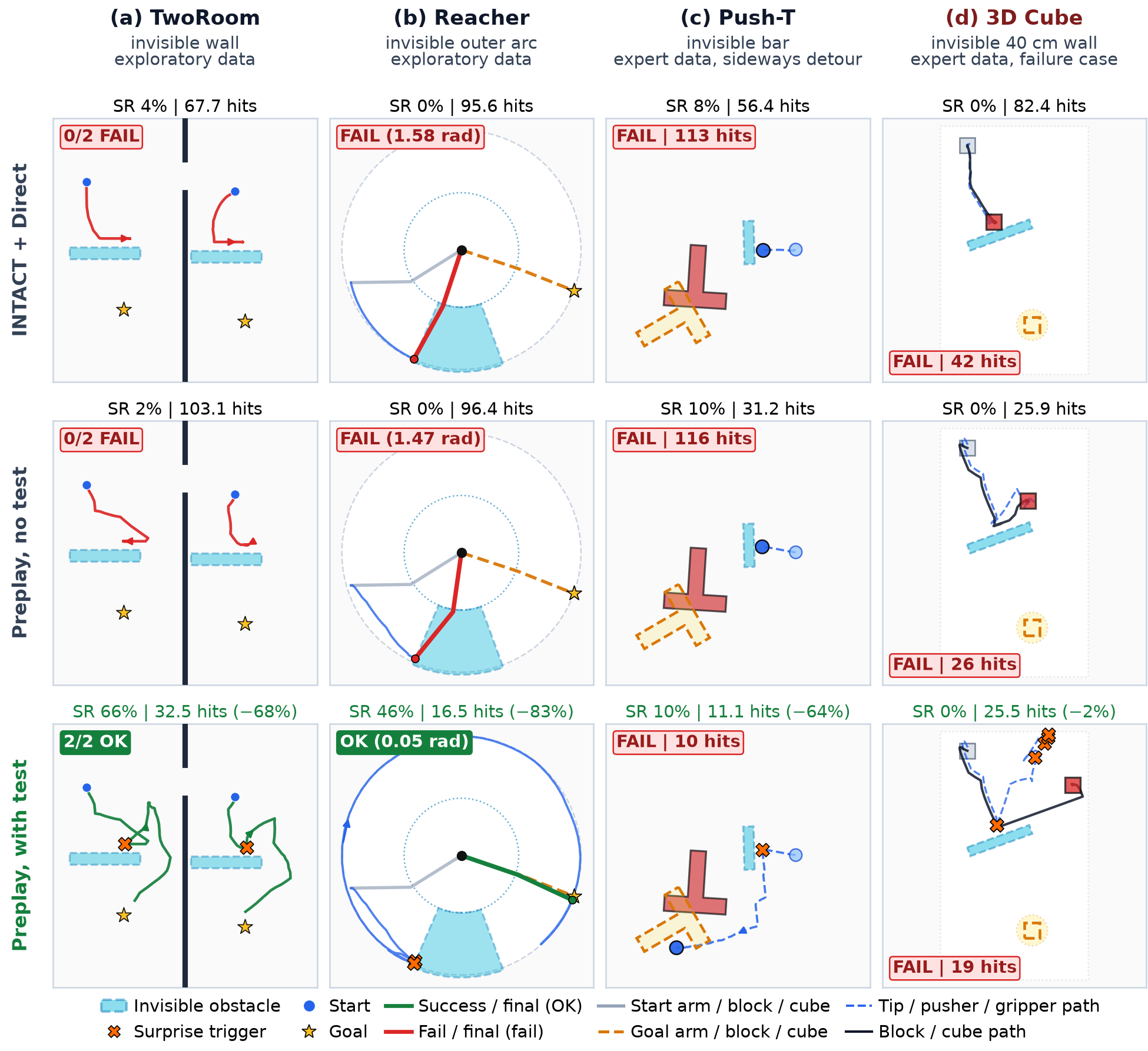}
\caption{\textbf{Getting around invisible obstacles} (same tasks across \intact{}+Direct and frozen \lewm{}+\ours{} without and with the surprise test, unified $P{=}0$). Rows: \intact{}+Direct, \ours{} without the test, \ours{} with the test; columns (a)--(d): environments. Cyan: the invisible obstacle (never shown in the image). Orange crosses: points where the surprise test fired. (a)~TwoRoom: both agents detect the wall and reroute through the side gap (50-task SR 2\% to 66\%). (b)~Reacher: after hitting the outer arc, the agent swings around the opposite way to reach the target (0\% to 46\%). (c)~Push-T: with expert-only demonstrations, the sideways detour clears the invisible bar and cuts contacts by 64\% (31.2 to 11.1), though re-establishing contact with the block from a side angle remains hard (10\% SR). (d)~3D Cube (failure case): the test fires on the invisible 40\,cm wall, but in this narrow grasp-and-transport corridor with straight-line demos the zero-gradient sideways detour fails to cross (0\% SR).}
\label{fig:ood}
\end{figure}

\paragraph{Is the surprise test enough on its own?}
A natural question is whether our surprise test would also help existing planners. We added the same test, with a repulsion term wrapped onto the model cost function that pushes away from detected collisions, to the official \lewm{}+CEM (\texttt{CEMSolver}) and \intact{}+Guarded (\texttt{GuardedCEMSolver}) planners. For \intact{} we additionally widened the local search after a collision ($\sigma$ from 0.25 to 0.60). Table~\ref{tab:twobytwo} shows that this does not help: CEM stays at 0\%, and \intact{} reaches only 12\% on TwoRoom and 0\% on Reacher. On TwoRoom the test fires for \intact{} (2.92 times per episode), but without a global plan the agent only slides back and forth along the glass. On Reacher it never fires at all, because \intact{}'s predictor is much noisier there (\qnn{} of 1.314 versus 0.054 for \lewm{}). Only the combination of the surprise test with the graph planner gets around the obstacle under our unified $P{=}0$ configuration: 66\% on TwoRoom (cutting contacts by 68\%) and 46\% on Reacher (cutting contacts by 83\%). Figure~\ref{fig:ood} shows examples.

\begin{table}[t]
\centering
\caption{\textbf{The surprise test helps only together with the graph planner.} Success rate on invisible-obstacle suites (50 tasks each, unified $P{=}0$ for \ours{}); in parentheses, mean number of contacts with the obstacle per episode. Without-test reference for \intact{} is \intact{}+Direct.}
\label{tab:twobytwo}
\small
\begin{tabular}{@{}l cc cc@{}}
\toprule
& \multicolumn{2}{c}{TwoRoom, invisible wall} & \multicolumn{2}{c}{Reacher, invisible arc} \\
\cmidrule(lr){2-3} \cmidrule(lr){4-5}
\textbf{Method} & without test & with test & without test & with test \\
\midrule
\lewm{} + CEM & 0.0 & 0.0 & 0.0 & 0.0 \\
\intact{} + Guarded ($\sigma \to 0.60$) & 4.0 & 12.0 (41.7) & 0.0 & 0.0 (86.0) \\
\lewm{} + Ours ($P{=}0$) & 2.0 (103.1) & \textbf{66.0} (32.5) & 0.0 (96.4) & \textbf{46.0} (16.5) \\
\bottomrule
\end{tabular}
\end{table}

\begin{figure}[t]
\centering
\includegraphics[width=\textwidth]{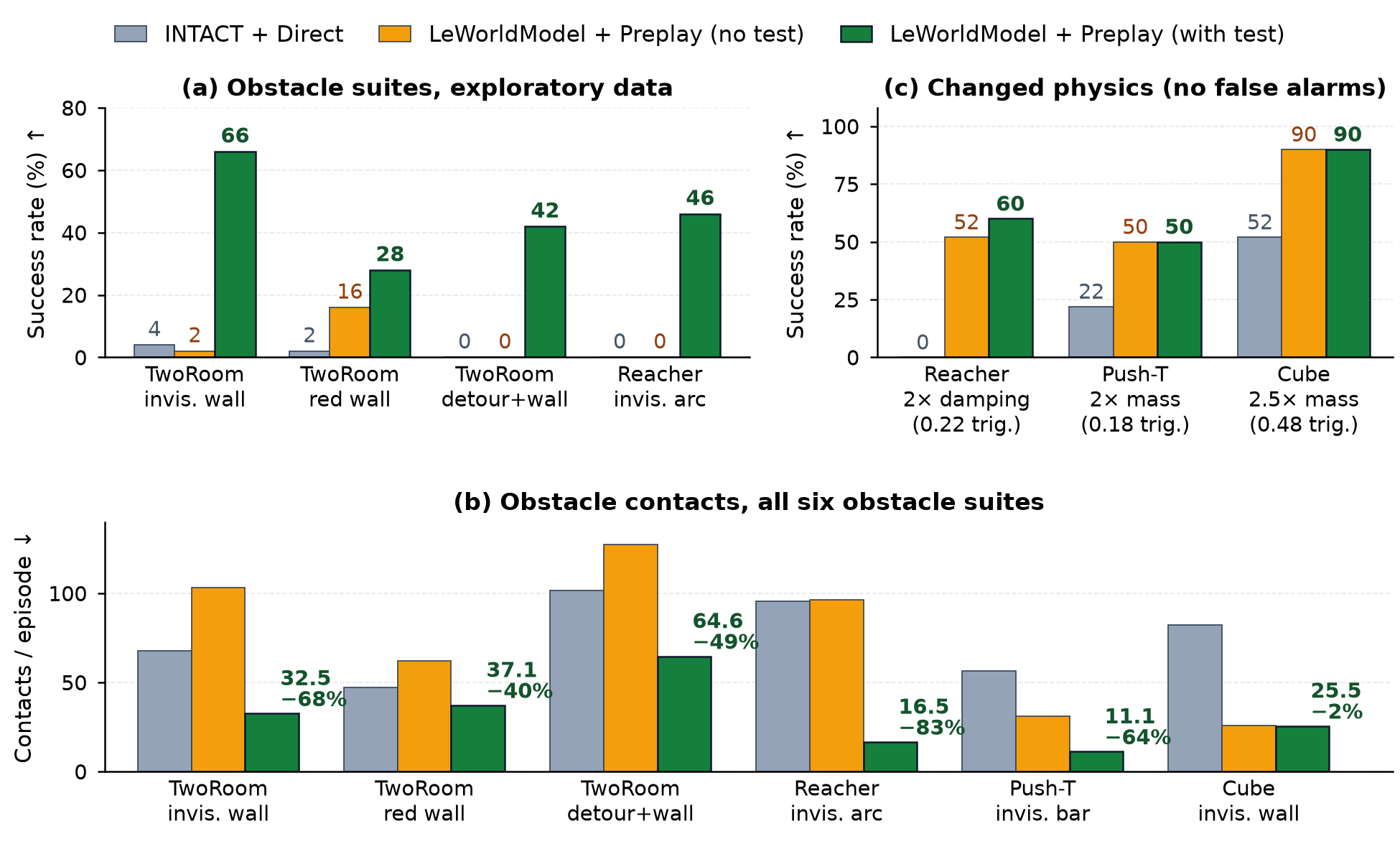}
\caption{\textbf{Summary across all nine out-of-distribution suites} (Table~\ref{tab:ood}, 50 tasks each, unified $P{=}0$). (a)~Success rate on obstacle suites with exploratory data. (b)~Mean obstacle contacts per episode (lower is better) across all six obstacle suites: the surprise test cuts contacts by 40\%--83\% on TwoRoom, Reacher, and Push-T. (c)~Success rate under changed physics (doubled damping or heavier objects): the stuck ratio prevents false alarms and preserves or improves success.}
\label{fig:ood_bars}
\end{figure}

\begin{figure}[t]
\centering
\includegraphics[width=\textwidth]{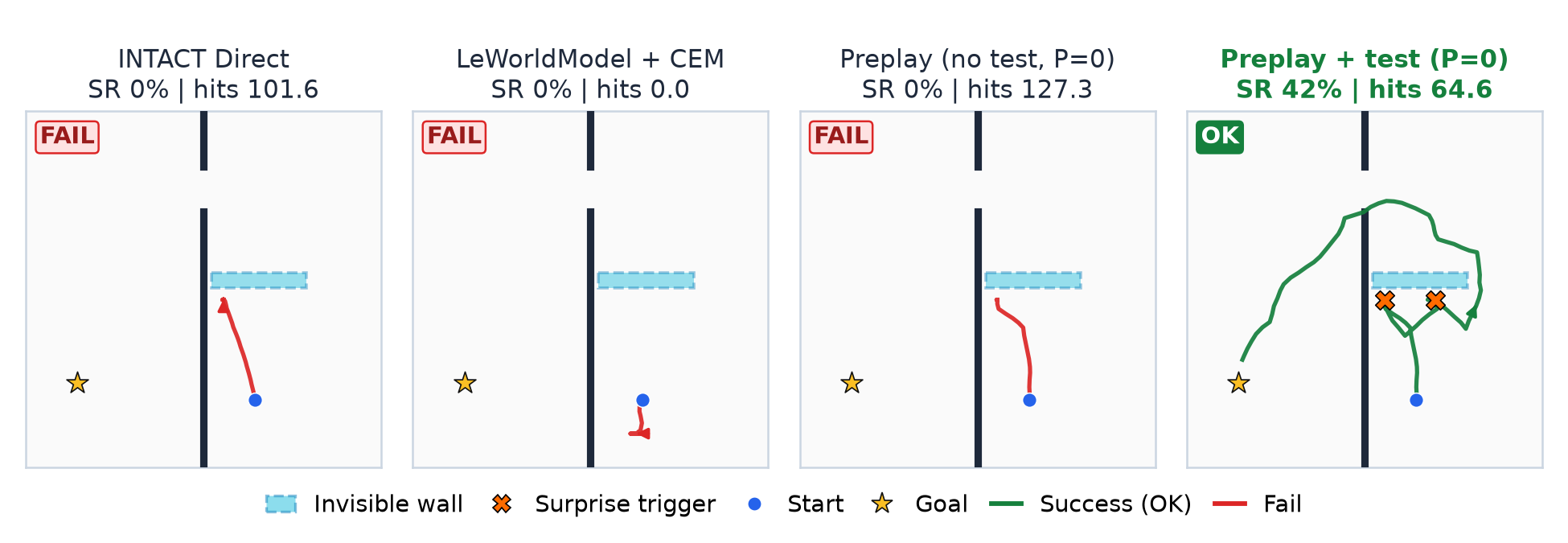}
\caption{\textbf{The hardest suite: a detour through the door with an invisible wall in front of it.} All baselines and \ours{} without the surprise test fail (0\%). With the unified $P{=}0$ all-frame graph and scale-invariant pruning, \ours{} detects the wall (orange crosses) and reaches 42\% success (Table~\ref{tab:ood}), while remaining tasks fail when pruning disconnects the 33\,px gap.}
\label{fig:compound}
\end{figure}

\paragraph{Results on all obstacle and physics suites.}
Table~\ref{tab:ood} and Figure~\ref{fig:ood_bars} report \lewm{}+Ours under our single unified zero-gradient configuration ($P{=}0$, all-frame sparse graph, stuck ratio 0.5, direction cosine 0.3) with and without the surprise test on all nine out-of-distribution suites. The outcome depends on the kind of training data.
\begin{itemize}
  \item \textbf{Exploratory data (TwoRoom, Reacher).} The graph contains alternative routes, and the surprise test finds them cleanly without any gradient steps. Success rises from 2\% to 66\% (TwoRoom, invisible wall; contacts $-68\%$), from 16\% to 28\% (TwoRoom, visible red wall; contacts $-40\%$), from 0\% to 46\% (Reacher, invisible arc; contacts $-83\%$), and from 52\% to 60\% (Reacher, doubled damping).
  \item \textbf{Detour plus invisible wall.} On the hardest compound suite—a cross-room detour with an invisible wall leaving only a 33\,px gap in front of the door—all baselines and \ours{} without the test score 0\%. With the unified all-frame graph and scale-invariant pruning ($P{=}0$), \ours{} raises success to 42\% and cuts contacts nearly in half ($-49\%$, Figure~\ref{fig:compound}). Over half the tasks still fail when pruning disconnects the narrow doorway gap, leaving clear room for improvement.
  \item \textbf{Expert-only data (Push-T, Cube).} The graph has no alternative routes, so the agent relies on the zero-gradient sideways detour. On Push-T this detects the invisible bar reliably and reduces obstacle contacts by 64\% (31.2 to 11.1), while success stays at 10\% because re-establishing contact with the block from a side angle never appears in straight-line demonstrations. On 3D Cube, the 40\,cm wall sits across a narrow grasp-and-transport corridor and success remains 0\% without gradient refinement.
  \item \textbf{Heavier objects.} On both heavier-object suites the surprise test leaves success completely unchanged—50\% on $2\times$ Push-T (0.18 triggers/ep) and 90\% on $2.5\times$ Cube (0.48 triggers/ep)—confirming that the stuck ratio separates changed physics from rigid obstacles.
\end{itemize}

\begin{table}[t]
\centering
\caption{\textbf{All nine out-of-distribution suites on frozen \lewm{}} (50 tasks each, unified $P{=}0$ all-frame sparse graph, stuck ratio $0.5$, cosine $0.3$). Contacts: mean number of contacts with the obstacle per episode; the change is relative to \ours{} without the test. \intact{}+Direct is shown for reference.}
\label{tab:ood}
\small
\begin{tabular}{@{}ll cc cc cc@{}}
\toprule
& & \multicolumn{2}{c}{\intact{} + Direct} & \multicolumn{2}{c}{\begin{tabular}{@{}c@{}}\lewm{}+Ours\\no test\end{tabular}} & \multicolumn{2}{c}{\begin{tabular}{@{}c@{}}\lewm{}+Ours\\with test\end{tabular}} \\
\cmidrule(lr){3-4} \cmidrule(lr){5-6} \cmidrule(lr){7-8}
\textbf{Environment} & \textbf{Suite} & SR & Contacts & SR & Contacts & SR & Contacts (change) \\
\midrule
TwoRoom & Invisible wall              & 4.0 & 67.7  & 2.0  & 103.1 & \textbf{66.0} & 32.5 ($-68\%$) \\
TwoRoom & Visible red wall            & 2.0 & 47.3  & 16.0 & 61.9  & \textbf{28.0} & 37.1 ($-40\%$) \\
TwoRoom & Detour + invisible wall     & 0.0 & 101.6 & 0.0  & 127.3 & \textbf{42.0} & 64.6 ($-49\%$) \\
Reacher & Invisible arc               & 0.0 & 95.6  & 0.0  & 96.4  & \textbf{46.0} & 16.5 ($-83\%$) \\
Reacher & $2\times$ damping           & 0.0 & --    & 52.0 & --    & \textbf{60.0} & -- \\
Push-T  & Invisible bar               & 8.0 & 56.4  & \textbf{10.0} & 31.2 & \textbf{10.0} & 11.1 ($-64\%$) \\
Push-T  & $2\times$ mass              & 22.0 & --   & \textbf{50.0} & -- & \textbf{50.0} & -- \\
Cube    & Invisible wall              & 0.0 & 82.4  & 0.0  & 25.9  & 0.0  & 25.5 ($-2\%$) \\
Cube    & $2.5\times$ mass            & 52.0 & --   & \textbf{90.0} & -- & \textbf{90.0} & -- \\
\bottomrule
\end{tabular}
\end{table}

\section{Related Work}
\label{sec:related}

\paragraph{Latent world models.}
Early latent world models such as PlaNet~\citep{hafner2019planet} and DreamerV3~\citep{hafner2025dreamerv3} learn latents by reconstructing pixels, and TD-MPC2~\citep{hansen2024tdmpc2} learns latents together with rewards and values for specific tasks. JEPA-style models avoid reconstruction and instead prevent representation collapse with variance and covariance regularizers~\citep{bardes2022vicreg,balestriero2025lejepa}. Examples include I-JEPA~\citep{assran2023ijepa}, PLDM~\citep{sobal2025pldm}, SVReg~\citep{ren2026svreg}, \lewm{}~\citep{maes2026lewm}, and models built on spatial patch features such as DINO-WM~\citep{zhou2024dinowm} and V-JEPA\,2-AC~\citep{assran2025vjepa2}. These models are typically used with CEM or with gradient-based shooting such as LEAP~\citep{pham2026leap} (which additionally trains goal-conditioned proposal and energy modules; since its official code is not publicly released, we evaluate plain zero-training L-BFGS shooting as IVP-LBFGS). \intact{}~\citep{sun2026intact} trains a goal-directed actor jointly with the world model, which is fast on short tasks but has no mechanism for long detours. \ours{} is complementary to all of these: it leaves the world model unchanged and replaces only the planner.

\paragraph{Boundary-value planning and graphs in latent space.}
Direct collocation~\citep{kelly2017collocation} solves boundary-value problems when the dynamics are known in closed form. Probabilistic roadmaps (PRM)~\citep{kavraki1996prm} connect sampled configurations into a graph and search it, but require a known configuration space and a collision checker. Latent motion planning~\citep{ichter2019latentmp} builds such graphs in a learned latent space but still assumes an explicit collision checker, and LatCo~\citep{rybkin2021latco} optimizes latent trajectories with a pixel-reconstructing model and a reward. Closest to our graph, SPTM~\citep{savinov2018sptm} and SoRB~\citep{eysenbach2019sorb} build graphs over previously observed states and plan by graph search; they decide which states are connected with a learned reachability classifier or a goal-conditioned value function, trained for that purpose. Our graph needs none of these: an edge is kept only if the action proposed by the IDM, rolled out through the frozen world model, actually reaches the next latent, so the world model and the IDM together serve as the collision checker.

\paragraph{Inverse dynamics models.}
IDMs are widely used to label actions in unlabeled video~\citep{baker2022vpt,du2023unipi}. We use an IDM for a different purpose: together with the frozen forward model, it gives a test of whether a latent step is executable, which we use both to build the planning graph and to locate obstacles.

\paragraph{Preplay in the hippocampus.}
Place cells in the rodent hippocampus fire in sequences that trace paths through an environment. Such sequences are replayed after experience and, more surprisingly, some sequences that later represent a novel route are already present before the animal has run it~\citep{dragoi2011preplay}. We use the term only as an analogy: \ours{} rehearses a full path through the world model's latent space before acting, instead of discovering the path step by step through forward search. We make no claim about how the brain implements this.

\section{Discussion}
\label{sec:discussion}

We group the open issues by where they come from. The first two concern design choices of \ours{}. The next two come from the training data and the frozen encoder rather than from the planner. The last one is minor.

\begin{enumerate}
  \item \textbf{Two thresholds are set empirically.} The feasibility threshold ($c < 0.25$) and the stuck ratio (0.5) are chosen by hand and used unchanged in all environments. In environments or tasks that differ substantially from ours, they may need to be learned jointly during training or fine-tuned on the new environment.
  \item \textbf{No online adaptation to changed physics.} The surprise test correctly ignores heavier objects and higher damping, but the planner does not adapt to them either.
  \item \textbf{Expert-only data offers no detours.} On Push-T and Cube the training data contains only straight-line demonstrations. Our sideways detour avoids the obstacle but then struggles to re-establish contact with the object from an unfamiliar angle.
  \item \textbf{A global image embedding can be misled by visible changes.} All models we use summarize each image in one vector. Adding a visible red wall to TwoRoom shifts this vector by about $0.57\,\dbar$, which the model reads as a change in the agent's position of about 15\,px. This limits success on that suite to 28\%.
  \item \textbf{Pruning can disconnect the graph.} When an obstacle leaves only a narrow passage, the graph built from training data may have no remaining path after pruning.
\end{enumerate}

\section{Conclusion}
\label{sec:conclusion}

Pretrained JEPA world models are better than their planners suggest. Planners that search forward from the current state alone get trapped on any task that requires a detour. A small inverse dynamics model, combined with the frozen world model, gives a simple test of whether a latent step can be executed. Using this test to build a graph of feasible transitions lets us plan from both ends at once, recover actions without gradients, and reroute around obstacles that the model has never seen. On four benchmarks, adding \ours{} to a frozen \lewm{} raises success on long-detour tasks from 8.0\% to 85.0\% with about 1,400$\times$ fewer world-model calls, outperforms \intact{} (24.0\%), which retrains the world model together with its planner, and makes progress on invisible obstacles where all other methods fail. It also works unchanged on the frozen world models of \intact{}. Because it needs only the frozen encoder, the frozen predictor, and unlabeled training trajectories, \ours{} can be plugged into existing JEPA world models as they are.

\paragraph{Reproducibility.}
We release the code for \ours{} (MIT license), the four trained IDMs (6\,MB in total) with their action ranges and \qnn{} statistics, and the 13 test suites (CC-BY-4.0, under 1\,MB). We do not redistribute any upstream weights or data; a script downloads the official \lewm{} and \intact{} checkpoints from their original sources.

\clearpage
\bibliographystyle{plainnat}
\bibliography{references}

\clearpage
\appendix
\section{Parameter Settings}
\label{app:hparams}

The planner uses a single configuration for all four environments and both world-model families; none of its settings is tuned per environment. Table~\ref{tab:hparams} groups the settings by role. (i)~Three quantities are statistics computed automatically from the training data of each frozen model. (ii)~Two dimensionless thresholds decide the behavior of the planner: the feasibility threshold and the stuck ratio. (iii)~The remaining settings bound the search, train the IDM, or define the evaluation protocol.

\begin{table}[!htbp]
\centering
\caption{\textbf{All parameter settings.} Planner settings are shared across environments and world models.}
\label{tab:hparams}
\begin{tabular}{@{}>{\raggedright\arraybackslash}p{2.9cm}>{\raggedright\arraybackslash}p{3.5cm}>{\raggedright\arraybackslash}p{\dimexpr\textwidth-6.4cm-4\tabcolsep\relax}@{}}
\toprule
\textbf{Group} & \textbf{Setting} & \textbf{Value} \\
\midrule
(i) Data statistics (automatic) & Step size $\dbar$ (Eq.~\ref{eq:dbar}) & median of $\lVert z_{t+1} - z_t \rVert_2$ over training transitions \\
& Action range for $\operatorname{clip}$ & per dimension, 0.5\% and 99.5\% quantiles of the training action blocks \\
 & Collision threshold \qnn{} & 99th percentile of $e_t$ (Eq.~\ref{eq:q99}) on held-out transitions \\
\midrule
(ii) Thresholds & Feasibility (Eq.~\ref{eq:cycle}) & $c < 0.25$ \\
 & Stuck ratio (Eq.~\ref{eq:q99}) & observed move $< 0.5\times$ predicted move \\
\midrule
(iii) Search & Bridge candidates & 16 nearest nodes of other trajectories within $3\dbar$; observed time edges have weight $1.0$, bridges $1 + c$ \\
 & Endpoint connections & 12 nearest nodes of $z_0$ and of $z_g$, edge cost $3c$; Dijkstra path-cost cap $30.0$ \\
 & Shortcutting & chain deduplication ($0.15\dbar$ / $0.10\dbar$); greedy jump up to 6 hops ahead with $c < 0.25$ \\
 & Graph editing & all graph nodes within $3\dbar$ passing $c < 0.25$ from the predicted state (no count cap); incoming edges to blocked nodes and outgoing edges from local source nodes with mean-action cosine $> 0.30$ receive $+80$ penalty \\
 & Sideways detour & perpendicular to the blocked direction; on 3D Cube, adds a slight upward lift ($0.35\times$ action scale) with gripper closed \\
 & Expected move (Eq.~\ref{eq:q99}) & predicted move $> 0.2\dbar$ \\
 & Polish steps $P$ & 0 by default; in Table~\ref{tab:polish}, Adam with lr 0.12 and loss $w\cdot$track $+\,3\cdot$terminal ($w = 0.4$ if the chain reaches the goal within $H$, else 1) \\
\midrule
(iii) IDM & Architecture & 3-layer MLP, 384 hidden units, LayerNorm, SiLU, dropout (0.1 on 2D \lewm{}, 0.05 on Push-T/Cube/\intact{}), input $[z_t, z_{t+1}, z_{t+1}{-}z_t]$ \\
 & Loss weights (Eq.~\ref{eq:idm}) & 0.5 / 1.0 / 0.15 / 1.0 (action terms are per-element means) \\
 & Optimizer & AdamW, 35--45 epochs, cosine schedule to $2{\times}10^{-5}$, gradient clipping at 2.0; lr $1.5{\times}10^{-3}$ (TwoRoom/Reacher/Push-T) or $10^{-3}$ (Cube/\intact{}); wd $2{\times}10^{-3}$ (2D \lewm{}), $10^{-4}$ (Push-T), $3{\times}10^{-4}$ (Cube/\intact{}); batch 256 (\lewm{}) or 512 (\intact{}) \\
\midrule
(iii) Data and protocol & Episodes & 500--1{,}200 training episodes for the IDM and graph (strictly disjoint from all held-out test suites) \\
 & Action block length $F$ & 5 (benchmark default) \\
 & Horizon / actions per plan / budget & Suite~1A: $H{=}5$, $R{=}5$, 50 steps; Suite~1B: $H{=}8$, $R{=}4$, 80--100 steps; OOD: $H{=}8$, $R{=}2$--$3$, 100--140 steps \\
\bottomrule
\end{tabular}
\end{table}

\paragraph{Meaning of the two thresholds.}
Since $c$ is a squared distance in units of $\dbar^2$, $c < 0.25$ means that the action proposed by the IDM lands, according to the world model, within half a typical step of the target latent. This separates steps that can be executed in one action block from steps that would jump across a wall. The stuck ratio separates a rigid obstacle from changed physics: when the agent hits an obstacle it moves less than half of the predicted distance, whereas a heavier object or higher damping slows the motion without stopping it.

\paragraph{GPU implementation.}
Graph construction searches neighbours with chunked \texttt{torch.cdist} and \texttt{topk} (1{,}024 nodes per chunk) and evaluates all feasibility scores in gradient-free batches of 2{,}048 IDM and predictor calls (using \texttt{bfloat16} autocast during Push-T ViT frame encoding). With $P = 0$, every step of a query (the one-step check, the 24 endpoint connections, each shortcut jump of up to 6 hops, and $<1$\,ms IDM action recovery) is a single batched GPU pass without automatic differentiation. Dijkstra's algorithm runs on the CPU (SciPy CSR, path-cost cap 30.0) and accounts for most of the remaining 40--240\,ms per-plan latency.

\section{Latent Space and IDM Diagnostics}
\label{app:probes}

Table~\ref{tab:probes} reports, for each frozen model, how well a linear map recovers the true state from the latent (probe $R^2$), the typical step size $\dbar$, and the feasibility score on real transitions and on random pairs. The two model families have very different step sizes, yet after normalizing by $\dbar$ the same threshold separates real from random transitions in every case.

\begin{table}[h]
\centering
\caption{\textbf{Diagnostics of the frozen latent spaces and the trained IDMs.} Feasibility score: mean $c$ on held-out real transitions / random pairs. Contrast: ratio of the two.}
\label{tab:probes}
\small
\begin{tabular}{@{}ll>{\raggedright\arraybackslash}p{6.4cm}ccc@{}}
\toprule
\textbf{Model} & \textbf{Env.} & \textbf{Linear probe $R^2$} & $\dbar$ & \textbf{Feasibility} & \textbf{Contrast} \\
 & & & & real / random & \\
\midrule
\lewm{}   & TwoRoom & agent position: 0.991 & 17.16 & 0.043 / 1.08 & $25\times$ \\
          & Reacher & fingertip 0.998, joints 1.000 & 8.78 & 0.028 / 4.26 & $151\times$ \\
          & Push-T  & agent 0.954, block 0.977, angle 0.913 & 4.98 & 0.065 / 14.06 & $217\times$ \\
          & Cube    & cube 0.993, gripper 0.972, opening 0.921 & 5.10 & 0.047 / 12.77 & $273\times$ \\
\midrule
\intact{} & TwoRoom & -- & 11.33 & 0.018 / 2.38 & $129\times$ \\
          & Reacher & -- & 6.38 & 0.028 / 8.15 & $291\times$ \\
          & Push-T  & -- & 6.01 & 0.044 / 9.01 & $205\times$ \\
          & Cube    & -- & 10.46 & 0.015 / 2.29 & $155\times$ \\
\bottomrule
\end{tabular}
\end{table}

\section{Test Suite Details}
\label{app:suites}

Each suite contains 50 tasks drawn from held-out trajectories and is reproducible from its seed.
\begin{itemize}
  \item \textbf{TwoRoom (4 suites).} \texttt{1b\_crosswall} (seed 2026); \texttt{2b\_ood\_red\_wall} (seed 5026; $60{\times}10$\,px visible wall attached to the room side, 33\,px gap); \texttt{2c\_ood\_invisible\_glass} (seed 5026; same geometry, not rendered); \texttt{2d\_compound\_crossdoor\_glass} (seed 7026; no overlap between start, goal, and door; minimum start clearance 35.1\,px, minimum door clearance 43.6\,px).
  \item \textbf{Reacher (3 suites).} \texttt{1b\_hard\_swing} (seed 2026); \texttt{2b\_ood\_invisible\_arc} (seed 5026; blocks radius $> 0.115$ within 0.38\,rad of the midpoint angle); \texttt{2c\_ood\_2x\_damping} (seed 6026; $2\times$ joint damping).
  \item \textbf{Push-T (3 suites).} \texttt{1b\_hard\_contact} (seed 2026; offset 60; at least 50\,px or 0.5\,rad of block motion; first 1,200 episodes excluded); \texttt{2b\_ood\_invisible\_bar\_truepush} (seed 5026; $84{\times}20$\,px bar; median required motion 75.0\,px / $38.7^\circ$; no overlap with the full block shape; episodes $\ge$ 3,600); \texttt{2c\_ood\_2x\_mass} (seed 6026; $2\times$ block mass and moment of inertia).
  \item \textbf{Cube (3 suites).} \texttt{1b\_hard\_3d\_pickplace} (seed 2026; at least 18\,cm, median 24.5\,cm; episodes $\ge$ 3,000); \texttt{2b\_ood\_invisible\_3d\_wall} (seed 5026; 40\,cm-tall wall; median distance 33.7\,cm; no overlap with the cube or gripper along the path); \texttt{2c\_ood\_2p5x\_mass} (seed 6026; $2.5\times$ cube mass and inertia).
\end{itemize}

\section{Gradient-Refined ($P{=}10$) Long-Detour Comparisons}
\label{app:polish_vis}

\begin{figure}[p]
\centering
\includegraphics[width=\textwidth]{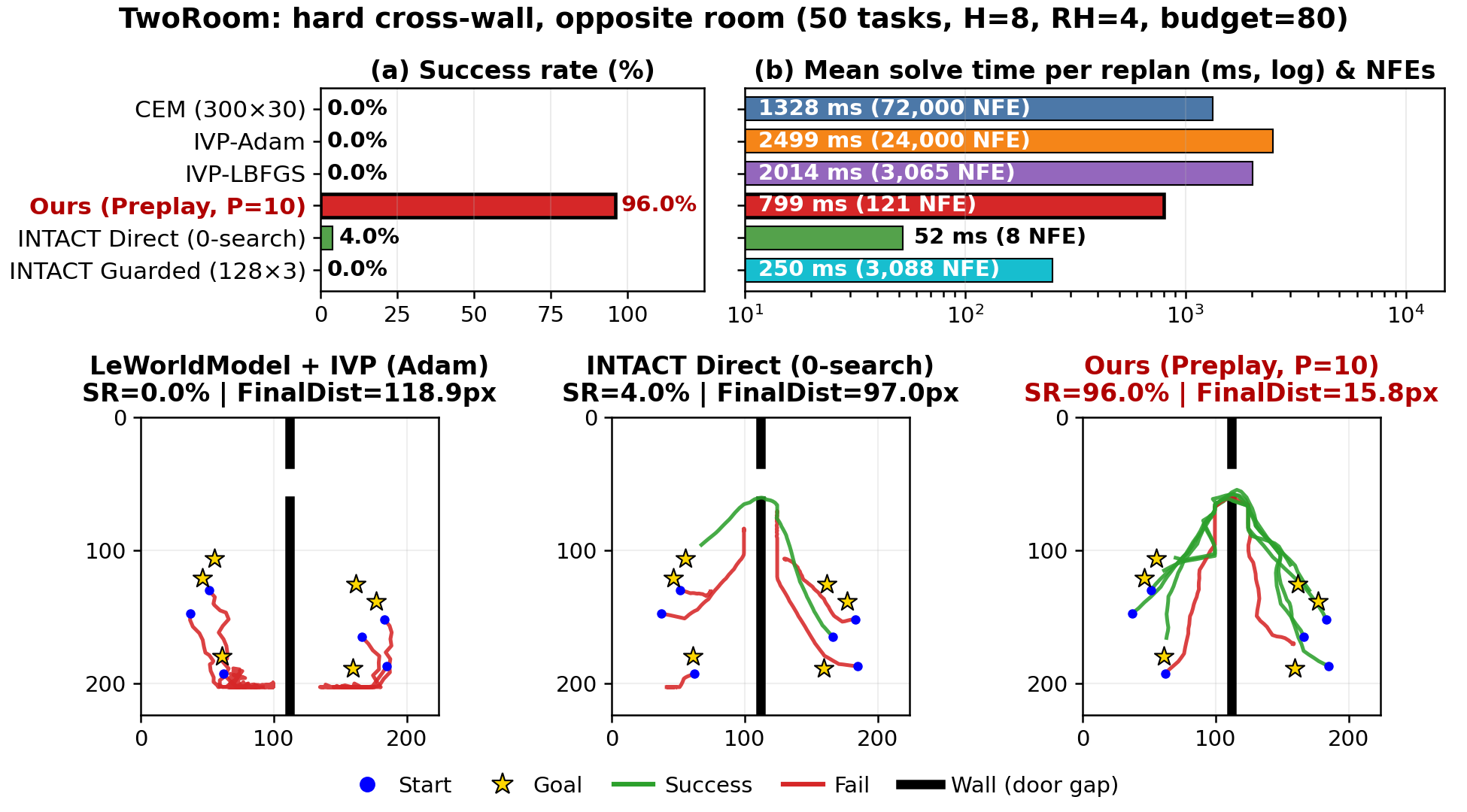}\\[4pt]
\includegraphics[width=\textwidth]{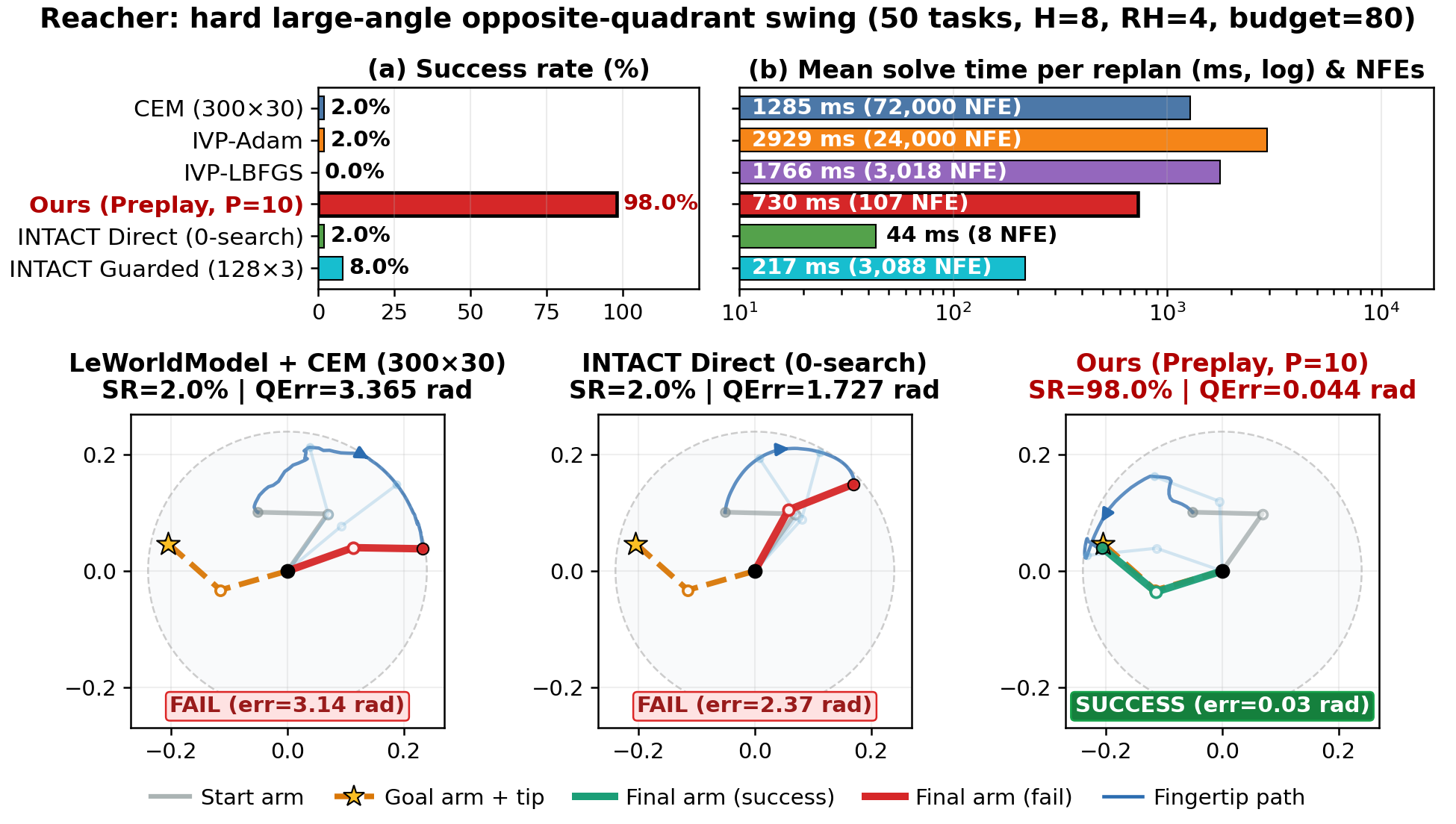}
\caption{\textbf{Gradient-refined ($P{=}10$) counterpart to Figure~\ref{fig:suite1b}} on the long-detour tasks (Suite~1B, frozen \lewm{}), part 1. Top: TwoRoom (256-landmark graph, 96\% / 799\,ms). Bottom: Reacher (256-landmark graph, 98\% / 730\,ms).}
\label{fig:suite1b_p10}
\end{figure}

\begin{figure}[p]
\centering
\includegraphics[width=\textwidth]{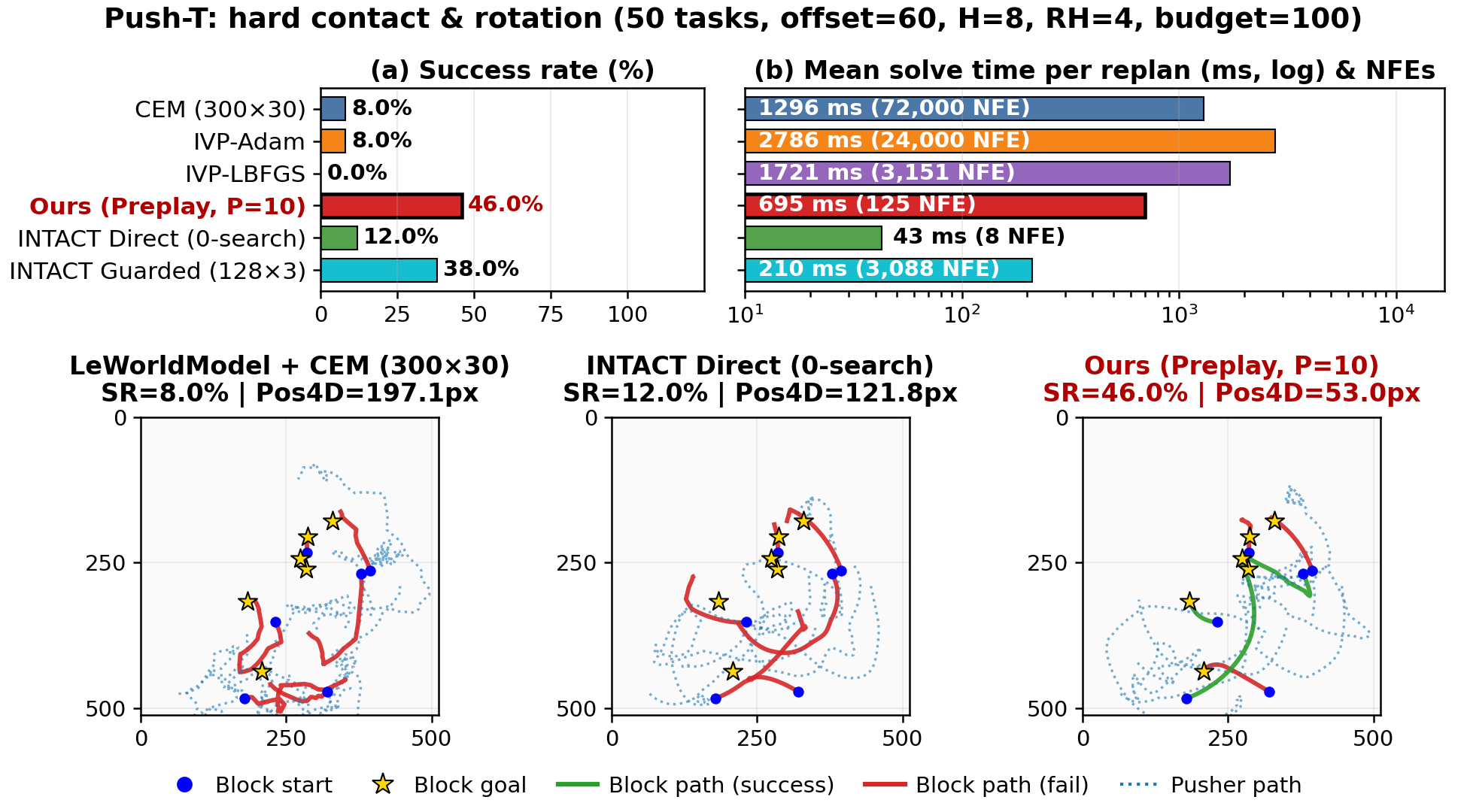}\\[4pt]
\includegraphics[width=\textwidth]{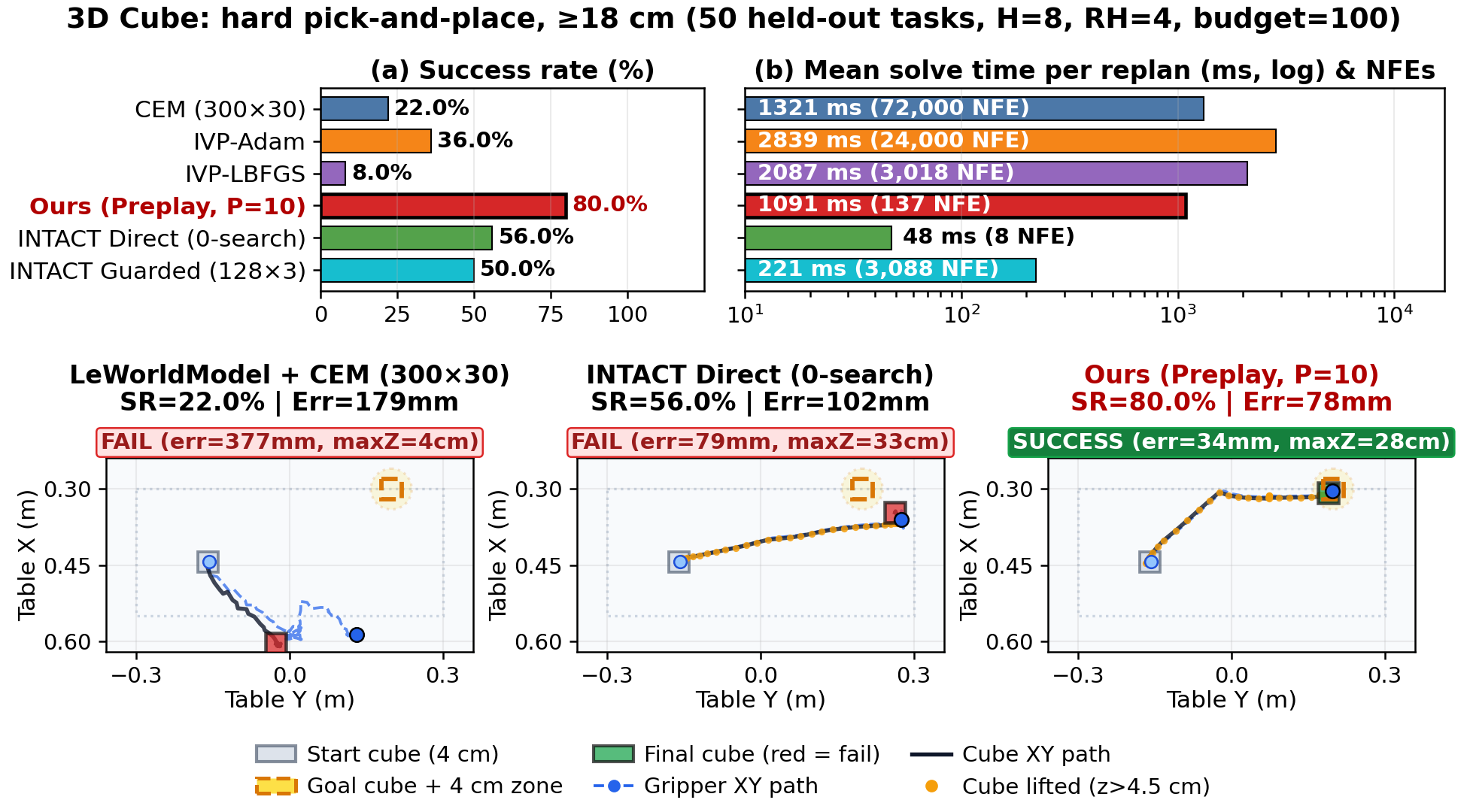}
\caption{\textbf{Gradient-refined ($P{=}10$) counterpart to Figure~\ref{fig:suite1b}}, part 2. Top: Push-T (all-frame sparse graph, 46\% / 695\,ms; block-centre and pusher paths). Bottom: 3D Cube (all-frame sparse graph, 80\% / 1,091\,ms).}
\label{fig:suite1b_p10b}
\end{figure}

For completeness, Figures~\ref{fig:suite1b_p10} and~\ref{fig:suite1b_p10b} show the gradient-refined ($P{=}10$) per-environment bar charts and example trajectories corresponding to the $P{=}10$ column in Table~\ref{tab:main} (using the 256-landmark graph on TwoRoom and Reacher, and the all-frame sparse graph on Push-T and Cube). Comparing Figures~\ref{fig:suite1b_p10}--\ref{fig:suite1b_p10b} against Figure~\ref{fig:suite1b} ($P{=}0$) illustrates the trade-off analyzed in Section~\ref{subsec:polish}: removing gradient polish cuts planning latency by 4--17$\times$ (e.g., Push-T: 695\,ms to 40\,ms; Cube: 1,091\,ms to 240\,ms) while improving success on Reacher (98\% to 100\%), Push-T (46\% to 54\%), and 3D Cube (80\% to 92\%).

\end{document}